\documentclass[lettersize,journal]{IEEEtran}
\usepackage[utf8]{inputenc}
\usepackage{cite}
\usepackage{picinpar}
\usepackage{amsmath}
\usepackage{amssymb}
\usepackage{bm}
\usepackage{url}
\usepackage{flushend}
\usepackage{soul}
\usepackage{multirow}
\usepackage{pifont}
\usepackage{alltt}
\usepackage{siunitx}
\usepackage{graphicx}
\usepackage{capt-of}
\usepackage{epstopdf}
\usepackage{pbox}
\usepackage{threeparttable}
\usepackage{adjustbox}
\usepackage{booktabs}
\usepackage{textcomp}
\usepackage[table,xcdraw]{xcolor}
\usepackage{float}
\usepackage{indentfirst}
\usepackage{multicol}
\usepackage{makecell}
\usepackage{hyperref}

\definecolor{bestresult}{HTML}{D6E6F5}
\definecolor{secondresult}{HTML}{FDEEDD}
\definecolor{myyellow}{rgb}{0.996, 0.972, 0.780}
\newcommand{\resultboxwidth}{3.5em}
\newcommand{\resultbox}[2]{%
    \begingroup
    \setlength{\fboxsep}{0pt}%
    \colorbox{#1}{\makebox[\resultboxwidth][c]{%
        \rule[-0.6\dp\strutbox]{0pt}{\dimexpr\ht\strutbox+0.6\dp\strutbox\relax}#2}}%
    \endgroup
}
\newcommand{\firstc}[1]{\resultbox{bestresult}{\textbf{#1}}}
\newcommand{\secondc}[1]{\resultbox{secondresult}{#1}}

\title{DIVE-Mapping: Metric-Divergence-Guided Large-Scale Multi-Session LiDAR Mapping}

\author{
    Xiaoyi Zhong\textsuperscript{1,2,*},
    Lijie Wang\textsuperscript{1,*},
    Xieyuanli Chen\textsuperscript{3,4},
    Yuxin Fan\textsuperscript{1},
    Shuhang Ji\textsuperscript{1,3},
    Kenghou Hoi\textsuperscript{1},
    Qianhao Wang\textsuperscript{1,3}, \\
    Jialiang Hou\textsuperscript{1,2,\ensuremath{\dagger}},
    and Fei Gao\textsuperscript{1,3,\ensuremath{\dagger}}%
    \thanks{\textsuperscript{*}Equal contribution (\texttt{\{xyzhong, lijiewang\}@zju.edu.cn}).}%
    \thanks{\textsuperscript{1}Institute of CyberSystems and Control, Zhejiang University, Hangzhou 310027, China.}%
    \thanks{\textsuperscript{2}Huzhou Institute, Zhejiang University, Huzhou 313000, China.}%
    \thanks{\textsuperscript{3}Differential Robot Technology Company, Ltd.}%
    \thanks{\textsuperscript{4}College of Intelligence Science and Technology, National University of Defense Technology, Changsha 410007, China.}%
    \thanks{\textsuperscript{\ensuremath{\dagger}}Corresponding author: Jialiang Hou and Fei Gao (e-mail: \texttt{fgaoaa@zju.edu.cn}).}%
}

\IEEEaftertitletext{%
    \begin{minipage}{\textwidth}
        \centering
        \includegraphics[width=1.0\textwidth]{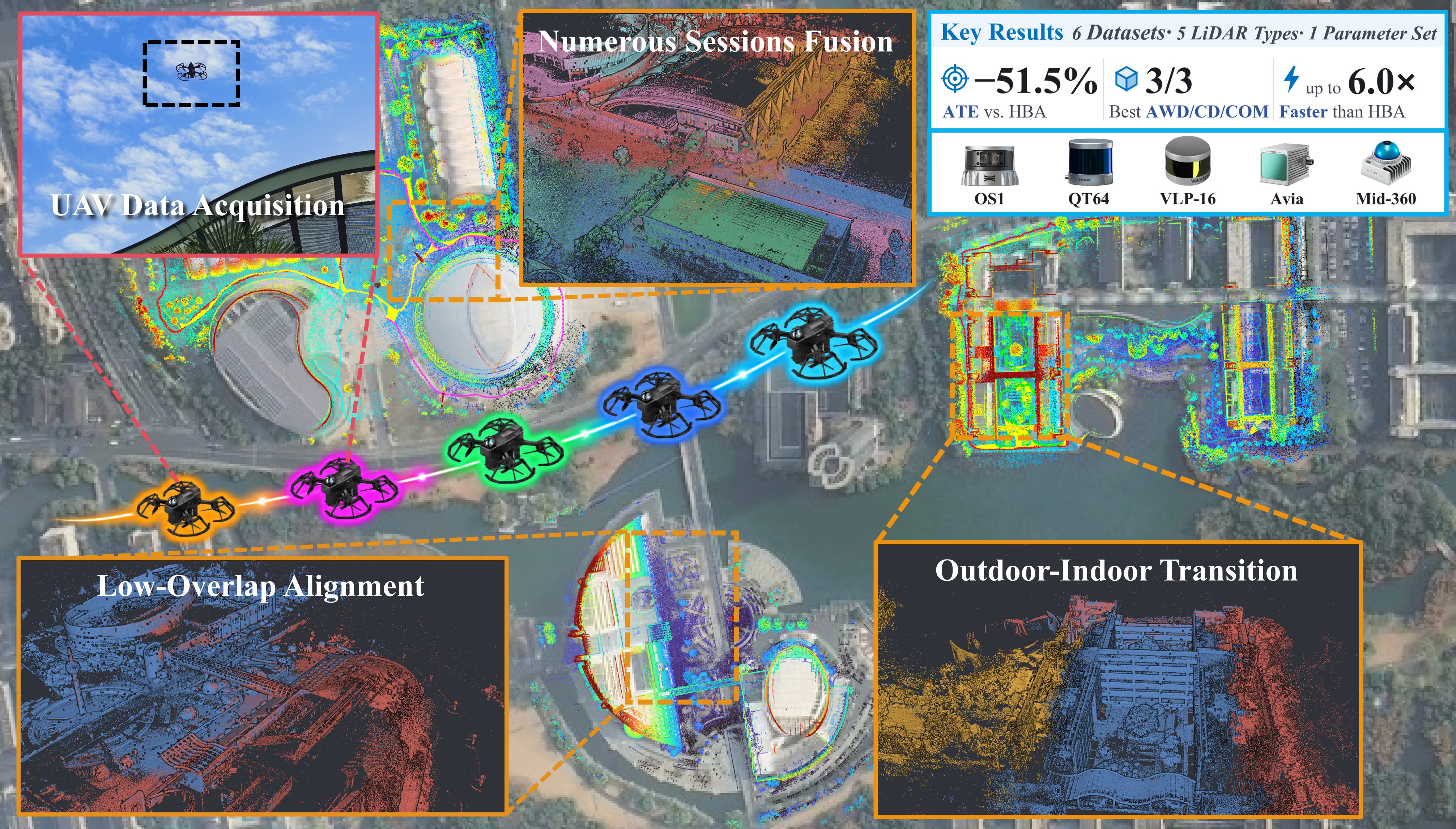}
        \captionof{figure}{\textbf{DIVE-Mapping} refines multi-session LiDAR maps across large-scale environments using a unified metric-divergence formulation. \textbf{Background}: Globally consistent multi-session point cloud reconstructed from UAV flights overlaid on satellite imagery. \textbf{Zoomed-in views}: Multi-flight UAV data acquisition and crisp cross-session geometric alignment across challenging scenes, including numerous-session fusion (6 flights), low-overlap areas, and outdoor--indoor transitions. \textbf{Top-right}: Across 6 datasets and 5 LiDAR sensors using a single parameter set, our method reduces ATE by $51.5\%$ over HBA~\cite{hba}, ranks first across all evaluated maps in AWD, CD, and COM, and runs up to $6.0\times$ faster.}
        \label{fig:head}
    \end{minipage}
}

\begin{document}

\bstctlcite{IEEEexample:BSTcontrol}

\maketitle

\begin{abstract}
Multi-session LiDAR mapping aligns independent trajectories while keeping overlapping scans geometrically consistent.
Pose graph optimization (PGO) corrects trajectory drift without eliminating point-cloud misalignment, whereas global LiDAR bundle adjustment (BA) scales poorly and local BA struggles with region selection, subproblem size control, and globally consistent fusion.
We present DIVE-Mapping, a metric-divergence-guided framework for large-scale multi-session mapping.
Evaluated directly on registered point clouds, metric divergence and its pose-information matrix provide a physically interpretable geometric criterion jointly capturing alignment evidence strength and directional observability across heterogeneous LiDARs and optimization stages.
From coarsely aligned trajectories, DIVE-Mapping extracts and verifies continuous overlap regions, uses pre-BA information to split large regions into size-controlled, strongly coupled subproblems for local spatial BA, and weights global PGO factors with post-BA information to propagate local refinements across sessions without per-dataset tuning.
Across public and self-collected datasets spanning five LiDAR types with a single parameter set, it outperforms multi-session SLAM, map-merging, and BA baselines in trajectory accuracy, map quality, and global relocalization, reducing average absolute trajectory error by $51.5\%$ while running up to $6.0\times$ faster and using up to $59.7\%$ less peak memory than hierarchical BA.
\end{abstract}


\section{Introduction}
Large-scale, high-precision 3D LiDAR maps provide persistent spatial priors for localization and planning~\cite{levinson}, enhance spatial perception for embodied manipulation~\cite{actinginmeters}, support operation under viewpoint and environmental changes~\cite{wolcott,ring++}, and record environments for monitoring and map maintenance~\cite{marani,slope,mapupdate}. Such maps are rarely acquired in a single pass: coverage, mission endurance, and map updates require repeated traversals or multiple vehicles operating in parallel. While real-time LiDAR or LiDAR--inertial odometry~\cite{fastlio,fastlio2,liosam,dliom,slict} reconstructs each session as a trajectory and undistorted scans in a local frame, multi-session mapping must establish cross-session associations and integrate these independent estimates into an accurate and globally consistent map~\cite{dclslam,lt-mapper,automerge,lamm}. In practical deployments, sessions frequently span heterogeneous LiDAR sensors with distinct scanning patterns, fields of view, and point densities~\cite{helipr,multi-mapcher}, as well as large-scale scenes where trajectories intersect across low-overlap passages, outdoor--indoor transitions, and weakly structured areas~\cite{ebadi2024subt,x-icp}. Consequently, pairwise geometric constraints vary substantially across space, with strongly constrained areas intertwined with weakly coupled transitions.

Existing multi-session SLAM~\cite{disco-slam,dclslam,swarm-slam,skid-slam,kimera-multi} and map-merging systems~\cite{automerge,lamm,ms-mapping,frame,lidar-vggt} primarily align sessions through cross-session loop closures and pose graph optimization (PGO). Because PGO operates on relative-pose factors rather than point-cloud geometry, it corrects trajectory drift while often leaving duplicated surfaces, blurred boundaries, and thickened structures even under small graph residuals~\cite{ms-mapping,lamm,automerge}, degrading downstream localization, free-space perception, and change detection. LiDAR bundle adjustment (BA)~\cite{PA,balm1,balm2,balm3,pss-ba,pss-goso,gpu-balm} directly refines geometry over shared structures, but multi-session observations are linked by spatial overlap at arbitrary timestamps rather than temporal adjacency~\cite{balm1,balm2,hba}. Jointly optimizing the entire merged map via global BA~\cite{nvms} incurs rapidly growing memory and runtime overhead as sessions accumulate; even when compact landmark representations~\cite{sem-lines,slim} are adopted to mitigate scale, spatially varying drift still degrades feature association and nonlinear convergence.

Restricting BA to local spatial windows before global pose-graph fusion, as in LEMON-Mapping~\cite{lemonmapping}, avoids full-map optimization, but existing designs rely on heuristics rather than an explicit model of pairwise geometric constraints. Fixed-radius windows around sparse loop closures miss overlap regions and fail to bound subproblem size as session count grows; grouping scans by proximity alone merges strongly coupled geometry with weakly constrained transitions; and heuristic global PGO weights fail to reflect varying geometric reliability and directional conditioning across sessions, often requiring per-dataset tuning to avoid boundary discontinuities or over-constraining weakly observable directions. 
Existing registration-uncertainty and observability estimators do not directly resolve these limitations: closed-form iterative closest point (ICP) covariances and residual-based criteria tend to underestimate true pose uncertainty in real-world scenes--becoming overconfident under unmodeled biases, initialization errors, or low overlap~\cite{cello3d,brossard_icp_cov,pomerleau2015review}--whereas sensor-specific noise models~\cite{voxelmap} and Hessian-based observability or degeneracy analyses~\cite{degeneracy,x-icp,hba,sparse-hba} remain tied to specific sensors or optimization stages and do not transfer consistently across heterogeneous LiDARs and multi-stage pipelines.
\begin{enumerate}
    \item How can we quantify pairwise geometric constraints to capture both correspondence reliability and directional observability?
    \item How can we extract and partition overlap regions into tractable local BA subproblems that preserve strong internal coupling?
    \item How can we reconcile local refinements and propagate them globally with principled geometric weights?
\end{enumerate}

To address these questions, we present DIVE-Mapping, a metric-divergence-guided framework for large-scale multi-session LiDAR mapping built around a single geometric criterion. Rather than inferring statistical covariances from sensor-specific beam models or relying on stage-specific heuristic weights, we evaluate geometric consistency directly on registered point clouds in metric space. Specifically, we formulate \textbf{\emph{metric divergence}} to jointly penalize residual misalignment and limited spatial overlap, so that a scan pair is rated reliable only when its aligned surfaces are both tight and broadly supported. Combining metric divergence with local surface-normal geometry yields an anisotropic pose-information matrix that captures both aggregate evidence strength and directional observability. Because this formulation operates solely on registered point clouds, it retains a generally stable and direct physical interpretation in metric space and transfers uniformly across heterogeneous LiDARs and optimization stages without per-dataset tuning.

Within our three-stage pipeline, local refinement first decouples overlap coverage from sparse place-recognition recall by discovering and verifying continuous overlap regions directly from coarsely aligned trajectories, providing reliable initial alignment across shared geometry. Rather than treating these overlapping components as monolithic problems or applying fixed-radius and fixed-count cuts, we then evaluate this geometric formulation prior to BA to obtain unified \emph{pre-BA information} that reveals each component's internal coupling structure. Large components are partitioned only along weak geometric boundaries, preserving strongly coupled structures intact while decomposing the problem into tractable, well-conditioned subproblems for independent local spatial BA.

Finally, to reconcile these independently refined subregions with the remaining trajectory segments without hand-tuned global weights, Divergence PGO re-evaluates the same geometric formulation after local BA to obtain \emph{post-BA information} and directly weight the global pose-graph factors. Well-constrained pairs strongly anchor the global trajectories in proportion to their geometric evidence, while weakly observable pose directions are handled rank-adaptively rather than over-constrained, eliminating boundary discontinuities and propagating local refinements smoothly across all sessions without per-dataset tuning.

We validate DIVE-Mapping using a single parameter set across five public benchmarks (14 sequences, including heterogeneous multi-LiDAR scenes) and a self-collected multi-flight quadrotor dataset, together spanning five LiDAR types. Fig.~\ref{fig:head} illustrates representative results on the self-collected dataset, highlighting six-flight map fusion and cross-session geometric alignment in low-overlap regions and at outdoor--indoor transitions. We additionally evaluate metric divergence under controlled synthetic perturbations. Across all 14 public sequences, our method achieves the lowest absolute trajectory error (ATE), reducing per-sequence error by an average of $51.5\%$ over hierarchical BA (HBA)~\cite{hba}, and by $48.9\%$ and $53.3\%$ over Voxel-SLAM~\cite{voxelslam} and LEMON-Mapping~\cite{lemonmapping} on jointly successful sequences. 
It also achieves superior geometric map agreement, completeness, and global relocalization performance under three place-recognition descriptors, while running 1.3$\times$--6.0$\times$ faster and using 42.3\%--59.7\% less peak memory than HBA.

Our main contributions are summarized as follows:
\begin{itemize}
    \item We present DIVE-Mapping, a complete multi-session LiDAR mapping system that refines coarsely aligned trajectories into globally consistent 3D maps. The full implementation will be open-sourced to support the  community.
    \item We formulate metric divergence, a physically interpretable point-cloud measure of misalignment and overlap, and derive an anisotropic pose-information matrix encoding evidence strength and directional observability.
    \item We design a metric-divergence-guided pipeline, achieving broad overlap coverage, tractable local BA, and global fusion without per-dataset tuning via trajectory-based extraction, pre-BA splitting, and post-BA Divergence PGO.
    \item We validate DIVE-Mapping with a single parameter set across six public and self-collected datasets spanning five LiDARs, demonstrating consistent gains in trajectory accuracy, map quality, relocalization, and efficiency.
\end{itemize}

\section{Related Works}
\subsection{Multi-Session Mapping and Map Merging}

Multi-session LiDAR SLAM extends trajectory estimation and map construction across repeated traversals or multiple robots. Graph-based collaborative systems use inter-session associations to connect local trajectory estimates for joint optimization. DiSCo-SLAM~\cite{disco-slam} pairs Scan Context~\cite{scancontext} place recognition with a two-stage global--local graph optimizer. DCL-SLAM~\cite{dclslam} combines peer-to-peer communication and LiDAR Iris~\cite{lidar-iris} descriptors with distributed PGO, applying pairwise consistency maximization (PCM)~\cite{pcm} to reject outlier inter-session loop closures.

Long-term mapping systems address continual state estimation, environmental change, and map growth across repeated sessions. LTA-OM~\cite{lta-om} reloads refined historical map points into the active estimator to constrain LiDAR--inertial odometry at revisited locations while archiving updated maps and trajectories for subsequent sessions. LT-mapper~\cite{lt-mapper} decouples multi-session alignment from change detection and map updating while accommodating residual trajectory errors. Yang et al.~\cite{lifelong3d} combine change detection with map version control, storing a base map alongside detected additions and removals to reconstruct historical map states. SLIM~\cite{slim} limits map growth through compact line and plane landmarks and keyframe sparsification, retaining structural primitives for subsequent registration and merging.

Map-merging systems take separately reconstructed session maps and trajectories as input to estimate their relative alignment and integrate their geometry. AutoMerge~\cite{automerge} uses viewpoint-invariant place recognition to associate city-scale segments and global PGO to assemble their trajectories. LAMM~\cite{lamm} pairs dynamic-point removal with outlier-loop rejection prior to merging, addressing both transient objects and erroneous inter-session constraints. FRAME~\cite{frame} uses learned place descriptors to detect inter-map overlap and initialize rigid transformations for heterogeneous multi-robot exploration, followed by generalized ICP (GICP)~\cite{gicp} refinement. Multi-Mapcher~\cite{multi-mapcher} aligns heterogeneous session maps via outlier-robust global registration and then performs radius search to generate inter-session constraints for anchor-node-based robust PGO.

Overall, existing multi-session SLAM and map-merging pipelines largely remain at pose-level optimization and rely on place-recognition descriptors to form cross-session constraints, leaving residual surface discrepancies and missed overlap where descriptor recall is sparse. By contrast, our framework shifts refinement from sparse pose-level closures to continuous point-cloud geometry discovered directly along coarsely aligned trajectories.

\subsection{LiDAR Bundle Adjustment and Regional Refinement}

LiDAR BA jointly refines scan poses through shared geometric primitives. Plane Adjustment~\cite{PA} co-optimizes planar landmarks and poses, whereas BALM~\cite{balm1} and BALM2~\cite{balm2} analytically marginalize landmarks into pose-only objectives using point-cluster statistics. To scale to large trajectories, HBA~\cite{hba} applies hierarchical overlapping windows with top-down PGO, while subsequent works accelerate optimization via distributed or GPU updates~\cite{balm3,gpu-balm}, smoothed surface fitting and subproblem clustering~\cite{pss-ba,pss-goso}, or adaptive octrees with loop-closure windows~\cite{gba-liom}, and extend BA with robust, uncertainty-weighted, semantic, or correspondence-free objectives~\cite{rso-ba,mad-ba,sgba,rkhs-ba}.

Multi-session BA pipelines extend these formulations in two main ways. One class jointly optimizes all sessions in a single flat problem: semantic-line mapping~\cite{sem-lines} and SLIM~\cite{slim} merge compatible line and plane landmarks across sessions for joint pose--landmark optimization, while NVMS-SLAM~\cite{nvms} follows cross-session PGO with global voxelized plane refinement. A second class organizes refinement into hierarchical or local BA subproblems. Voxel-SLAM~\cite{voxelslam} combines local sliding-window BA, verified BTC~\cite{btc} loop closures, hierarchical global voxel BA, and top-down PGO; MR-HBA~\cite{sparse-hba} selects spatially overlapping frames for intra-robot local BA and inter-robot global BA, transferring inverse-Hessian covariances into multi-robot PGO; and LEMON-Mapping~\cite{lemonmapping} extracts fixed-radius spatial BA windows around loop-closure midpoints and integrates sparsified BA relations into final PGO with stage-specific heuristic weights.

In summary, flat global BA suffers from scale and cross-session initialization sensitivity, hierarchical and landmark-based schemes remain vulnerable to initial inter-session misalignment, and fixed-radius local windows lack a geometric criterion to bound subproblem size without fracturing tightly coupled structures. Rather than imposing fixed spatial or temporal windows, we partition verified overlap components according to pairwise geometric coupling prior to local BA so that subproblem boundaries follow weak structural transitions.

\subsection{Geometric Uncertainty and Observability}

Covariance estimation methods propagate sensor noise and pose errors through geometric objectives. Censi~\cite{censi_icp_cov} derives a closed-form ICP covariance accounting for correspondence dependencies under measurement noise, Brossard et al.~\cite{brossard_icp_cov} combine an unscented transform for initialization uncertainty with a closed-form model of sensor noise and bias, and VoxelMap~\cite{voxelmap} propagates LiDAR range-bearing noise and pose uncertainty to world-frame points and plane parameters. To handle geometrically degenerate environments, Zhang et al.~\cite{degeneracy} threshold linearized normal-matrix eigenvalues to identify and project out weakly constrained pose directions, X-ICP~\cite{x-icp} evaluates point-to-plane contributions along rotational and translational Hessian eigenvectors to classify directional localizability, and Nubert et al.~\cite{learn-local} train a sparse 3D convolutional network to predict 6DoF localizability from single scans.

Mapping back ends incorporate these uncertainty estimates through factor weighting and cross-stage transfer. MS-Mapping~\cite{ms-mapping} assigns registration covariances to odometry and loop-closure factors in multi-session PGO, MAD-BA~\cite{mad-ba} weights point-to-plane residuals with a LiDAR uncertainty model during pose--surfel BA, and UAV-MapFusion~\cite{uav-mapfusion} weights odometry, loop-closure, and real-time kinematic (RTK) factors via registration and positioning covariances while setting plane-factor noise from cluster thickness. Across stages, HBA~\cite{hba} and MR-HBA~\cite{sparse-hba} transfer local BA Hessians to pose-graph factors, Hinduja et al.~\cite{degen-factors} formulate degeneracy-aware loop-closure factors constraining only the supported pose subspace, and SLIM~\cite{slim} applies nonlinear factor recovery after marginalization to assign information matrices to replacement factors.

Across these methods, uncertainty estimates are typically coupled to a specific sensor noise model, localizability classifier, or single-stage optimizer Hessian, limiting their transfer across heterogeneous LiDARs and between optimization stages. In contrast, we derive both aggregate evidence strength and directional observability directly from registered point clouds via metric divergence, yielding a physically interpretable geometric basis shared by local region partitioning and global pose-graph weighting without per-dataset tuning.

\section{System Overview}
\label{sec:overview}
\begin{figure*}[t]
  \centering
  \includegraphics[width=1.0\linewidth]{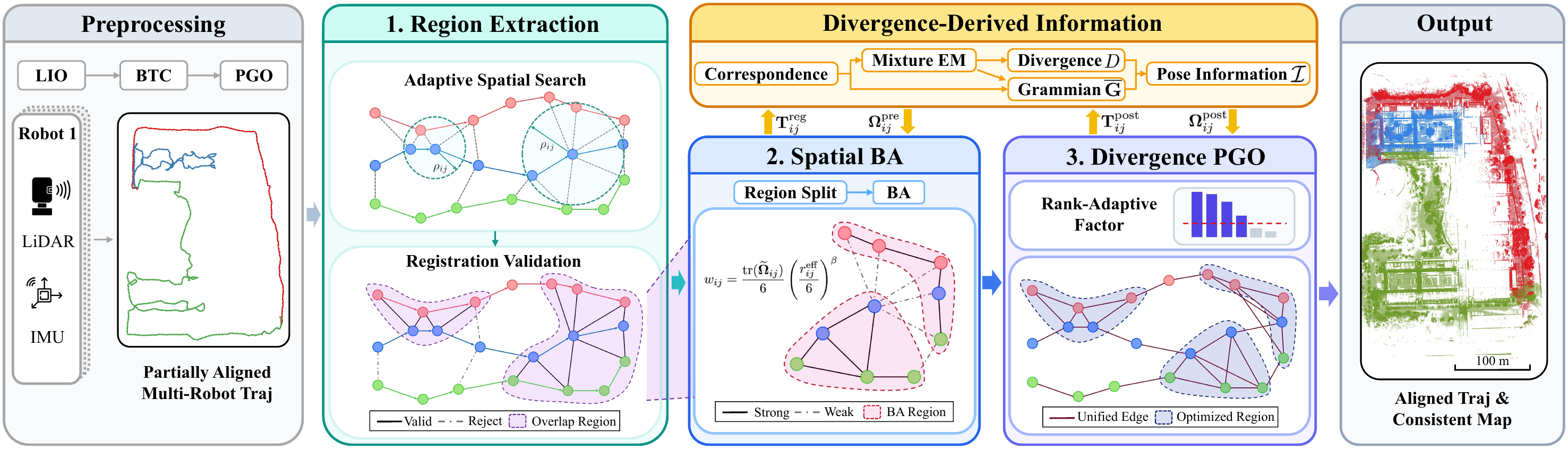}
  \caption{\textbf{Overview of DIVE-Mapping}. Every component of our framework is guided by our proposed metric divergence. Starting from coarsely aligned trajectories, registration-validated overlap regions are split using pre-BA pose information and independently refined by spatial BA. The refined relations are then integrated through post-BA information-weighted Divergence PGO to produce globally consistent trajectories and maps.}
  \label{fig:framework}
\end{figure*}

Fig.~\ref{fig:framework} illustrates the architecture and data flow of DIVE-Mapping. Before our refinement pipeline begins, a standard preprocessing stage establishes an initial coarse global alignment across sessions: each session is first reconstructed by LiDAR--inertial odometry (LIO) to produce undistorted keyframe scans $\{\mathcal{P}_i\}$, local poses, and consecutive intra-session odometry measurements $\{\mathbf{T}_{i,i+1}^{\mathrm{odom}}\}$, after which BTC~\cite{btc} place recognition, ICP verification, and an initial PGO in GTSAM~\cite{gtsam} estimate coarsely aligned keyframe poses $\{\mathbf{T}_i^{\mathrm{init}}\}$. Taking these scans, odometry measurements, and coarsely aligned poses as input, DIVE-Mapping refines the multi-session trajectories into globally consistent poses and a merged 3D point-cloud map.

At the center of the architecture lies a shared geometric evaluation module (Section~\ref{sec:divergence}) that acts on registered point clouds. Given any pair of keyframe scans $(\mathcal{P}_i,\mathcal{P}_j)$ and a candidate relative pose $\mathbf{T}_{ij}$, this module computes two coupled outputs: the scalar metric divergence $D_{ij}$ (Section~\ref{subsection:metric_divergence}) and the $6\times6$ anisotropic pose-information matrix $\mathcal{I}_{ij}(\mathbf{T}_{ij})$ (Section~\ref{subsection:pose_information}), which captures both aggregate evidence strength and directional observability. In our pipeline, this same formulation is evaluated at two points with distinct roles: prior to BA to compute pre-BA information $\boldsymbol{\Omega}_{ij}^{\mathrm{pre}}$ for graph partitioning, and after BA to compute post-BA information $\boldsymbol{\Omega}_{ij}^{\mathrm{post}}$ for global pose-graph factor weighting.

Around this shared geometric evaluation module, the refinement pipeline executes three sequential stages (Section~\ref{sec:refinement}):
\begin{enumerate}
    \item \emph{Region Extraction} (Section~\ref{subsection:region_extraction}) searches the coarsely aligned trajectories for spatial overlap and validates candidate scan pairs via registration, outputting verified overlap regions with registered relative poses $\{\mathbf{T}_{ij}^{\mathrm{reg}}\}$.
    \item \emph{Spatial BA} (Section~\ref{subsection:spatial_ba}) evaluates pre-BA information $\boldsymbol{\Omega}_{ij}^{\mathrm{pre}}=\mathcal{I}_{ij}(\mathbf{T}_{ij}^{\mathrm{reg}})$ to partition large overlap regions into strongly coupled subregions, and optimizes each subregion independently to produce refined pairwise poses $\{\mathbf{T}_{ij}^{\mathrm{BA}}\}$.
    \item \emph{Divergence PGO} (Section~\ref{subsection:divergence_pgo}) combines $\{\mathbf{T}_{ij}^{\mathrm{BA}}\}$ with $\{\mathbf{T}_{i,i+1}^{\mathrm{odom}}\}$ into the global edge measurements $\{\mathbf{T}_{ij}^{\mathrm{post}}\}$, re-evaluates post-BA information $\boldsymbol{\Omega}_{ij}^{\mathrm{post}}=\mathcal{I}_{ij}(\mathbf{T}_{ij}^{\mathrm{post}})$ to weight the global pose graph, and solves for the final multi-session trajectories and merged 3D map.
\end{enumerate}

\section{Divergence Modeling}
\label{sec:divergence}
\subsection{Metric Divergence Formulation}
\label{subsection:metric_divergence}

\begin{figure}[!t]
  \centering
  \includegraphics[width=1.0\linewidth]{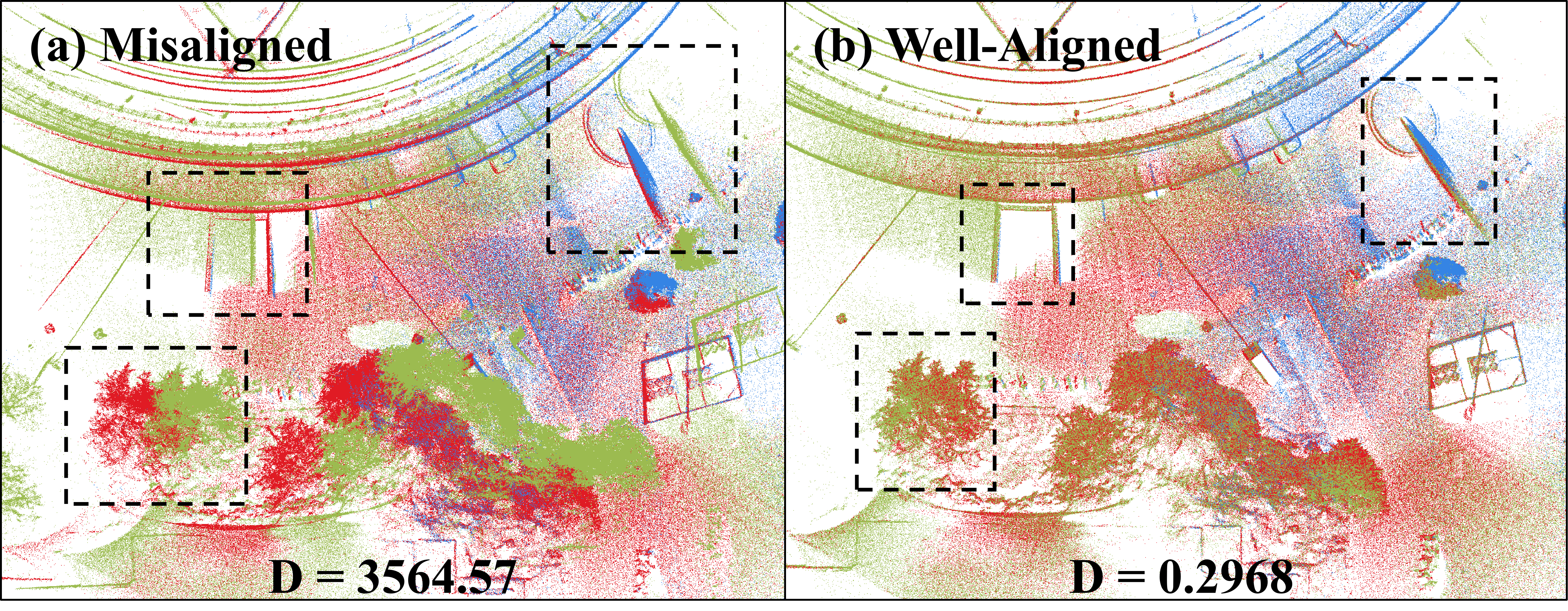}
  \caption{Metric divergence for (a) misaligned and (b) well-aligned multi-session point clouds. Colors denote the three sessions; $D$ is the maximum pairwise divergence. Our metric is highly sensitive to misalignment, separating the two cases by four orders of magnitude ($3564.57$ vs.\ $0.2968$).}
  \label{fig:divergence}
\end{figure}

To provide a unified geometric criterion for the refinement pipeline, we first formulate metric divergence to quantify geometric inconsistency between overlapping point clouds. Given two LiDAR frames $i$ and $j$, let $\mathbf{T}_{ij}=(\mathbf{R}_{ij},\mathbf{t}_{ij})$ denote their relative transformation. Before constructing correspondences, we voxel-downsample both point clouds at resolution $v_{\mathrm{div}}$. For each point $\mathbf{p}_{ij,k}$ in the downsampled source cloud of frame $i$, we query its nearest neighbor $\mathbf{q}_{ij,k}$ in the downsampled target cloud of frame $j$ and define the point-to-point residual vector and its magnitude as
\begin{equation}
    \mathbf{e}_{ij,k}=\mathbf{R}_{ij}\mathbf{p}_{ij,k}
    +\mathbf{t}_{ij}-\mathbf{q}_{ij,k},\quad
    r_{ij,k}=\|\mathbf{e}_{ij,k}\|.
    \label{eq:point_residual}
\end{equation}
Correspondences with $r_{ij,k}>\tau_r$ are rejected by a fixed search gate. Let $N_{ij}^{\mathrm{all}}$ denote the total number of points in the downsampled source cloud and $N_{ij}^{\mathrm{gate}}$ the number of residuals retained by the gate. Correspondences outside the gate are excluded from fitting the inlier distribution, but are accounted for when evaluating the overall overlap fraction between the two scans.

Conditioned on passing the gate, the retained residual magnitudes are modeled as a mixture of a truncated half-normal distribution and a uniform distribution:
\begin{equation}
    \begin{aligned}
    p(r_{ij,k})={}&\pi_{ij}^{\mathrm{cond}}
    \mathcal{N}_{+}^{[0,\tau_r]}(r_{ij,k}\mid 0,\sigma_{ij}^{2})\\
    &+(1-\pi_{ij}^{\mathrm{cond}})
    \mathcal{U}(r_{ij,k}\mid 0,\tau_r),
    \end{aligned}
    \label{eq:mixture_model}
\end{equation}
where $\mathcal{N}_{+}^{[0,\tau_r]}$ is a half-normal distribution truncated to $[0,\tau_r]$:
\begin{equation}
    \begin{aligned}
    \mathcal{N}_{+}^{[0,\tau_r]}(r\mid 0,\sigma^{2})
    &=\frac{\sqrt{2}}{\sigma\sqrt{\pi}\,Z(\sigma,\tau_r)}
    \exp\!\left(-\frac{r^{2}}{2\sigma^{2}}\right),\\
    Z(\sigma,\tau_r)
    &=\operatorname{erf}\!\left(\frac{\tau_r}{\sqrt{2}\sigma}\right),
    \end{aligned}
    \label{eq:truncated_half_normal}
\end{equation}
with $\operatorname{erf}(\cdot)$ denoting the Gaussian error function and $Z(\sigma,\tau_r)$ the half-normal probability mass within $[0,\tau_r]$. The outlier component $\mathcal{U}(r\mid 0,\tau_r)$ is uniform over $[0,\tau_r]$ with density $1/\tau_r$. Here, $\sigma_{ij}$ represents the inlier residual scale and $\pi_{ij}^{\mathrm{cond}}$ denotes the conditional inlier ratio among gated correspondences.

We estimate the mixture parameters via expectation--maximization (EM). In the E-step, the posterior inlier responsibility of each gated correspondence is updated as
\begin{equation}
    \gamma_{ij,k}=
    \frac{\pi_{ij}^{\mathrm{cond}}\mathcal{N}_{+}^{[0,\tau_r]}(r_{ij,k}\mid0,\sigma_{ij}^{2})}
    {\pi_{ij}^{\mathrm{cond}}\mathcal{N}_{+}^{[0,\tau_r]}(r_{ij,k}\mid0,\sigma_{ij}^{2})
    +(1-\pi_{ij}^{\mathrm{cond}})/\tau_r}.
    \label{eq:responsibility}
\end{equation}
In the M-step, the effective inlier count and conditional inlier ratio are updated via
\begin{equation}
    \left\{
    \begin{array}{l}
    N_{ij}^{\mathrm{eff}}=\displaystyle\sum_k\gamma_{ij,k},\\[0.4em]
    \pi_{ij}^{\mathrm{cond}}=
    \displaystyle\frac{N_{ij}^{\mathrm{eff}}}{N_{ij}^{\mathrm{gate}}}.
    \end{array}
    \right.
    \label{eq:em_updates}
\end{equation}
Because the truncation normalizer $Z(\sigma_{ij},\tau_r)$ depends on $\sigma_{ij}$, the scale parameter is updated by maximizing the expected complete-data log-likelihood over the bounded interval $\mathcal{S}=[\sigma_{\min},\sigma_{\max}]$:
\begin{equation}
    \begin{aligned}
    \sigma_{ij}
    &\leftarrow\operatorname*{arg\,max}_{\sigma\in\mathcal{S}}
    \Bigg[
    -N_{ij}^{\mathrm{eff}}\log\sigma\\
    &\quad -\frac{1}{2\sigma^{2}}
    \sum_k\gamma_{ij,k}r_{ij,k}^{2}
    -N_{ij}^{\mathrm{eff}}\log Z(\sigma,\tau_r)
    \Bigg],
    \end{aligned}
    \label{eq:sigma_mstep}
\end{equation}
where $\sigma_{\min}>0$ imposes a lower bound on the fitted scale and $\sigma_{\max}=50\tau_r$ provides a finite upper bound for numerical optimization.

While $(\sigma_{ij},\pi_{ij}^{\mathrm{cond}})$ characterize correspondence quality within the gate, they do not reflect the overall extent of spatial overlap: a small overlapping patch can yield a small $\sigma_{ij}$ and a high $\pi_{ij}^{\mathrm{cond}}$ even when most source points have no counterpart in the target scan. We therefore define the global inlier ratio as
\begin{equation}
    \pi_{ij}^{\mathrm{global}}
    \triangleq\frac{N_{ij}^{\mathrm{gate}}}{N_{ij}^{\mathrm{all}}}
    \pi_{ij}^{\mathrm{cond}}
    =\frac{N_{ij}^{\mathrm{eff}}}{N_{ij}^{\mathrm{all}}},
    \label{eq:global_inlier_probability}
\end{equation}
which measures the effective fraction of the source scan supported by the target. Combining the fitted residual scale with this global support yields the metric divergence:
\begin{equation}
    D_{ij}=\frac{\sigma_{ij}}
    {\sqrt{\pi_{ij}^{\mathrm{global}}}}.
    \label{eq:divergence}
\end{equation}
A low $D_{ij}$ requires both tight inlier residuals and broad spatial overlap, whereas large residuals or sparse overlap increase $D_{ij}$. As illustrated in Fig.~\ref{fig:divergence}, well-aligned multi-session point clouds exhibit substantially lower divergence than misaligned ones.

\subsection{Divergence-Derived Pose Information}
\label{subsection:pose_information}

Metric divergence quantifies the scalar consistency of a scan pair, but does not indicate which relative-pose degrees of freedom are geometrically constrained. To capture directional observability, we project the point-to-point error Jacobians onto local target surface normals and weight the resulting normal-projected constraints by the EM responsibilities.

Let $\delta\boldsymbol{\xi}_{ij}=[\delta\boldsymbol{\theta}_{ij}^{\top},\delta\mathbf{u}_{ij}^{\top}]^{\top}\in\mathbb{R}^6$ denote a rotation-first right perturbation in frame $i$, such that $\mathbf{T}_{ij}(\delta\boldsymbol{\xi}_{ij})=\mathbf{T}_{ij}\operatorname{Exp}(\delta\boldsymbol{\xi}_{ij}^{\wedge})$. With nearest-neighbor correspondences held fixed at the evaluated pose, the $3\times6$ Jacobian of the $k$-th point-to-point residual with respect to $\delta\boldsymbol{\xi}_{ij}$ is $\mathbf{J}_{ij,k}=\partial\mathbf{e}_{ij,k}/\partial\delta\boldsymbol{\xi}_{ij}$. Because a local surface constrains relative motion along its normal rather than tangentially, we estimate a unit surface normal $\mathbf{n}_{ij,k}\in\mathbb{R}^3$ at each target point $\mathbf{q}_{ij,k}$ via local $K$-nearest-neighbor principal component analysis (PCA)~\cite{pca} on the downsampled target cloud, and define the $1\times6$ normal-projected Jacobian as
\begin{equation}
    \mathbf{j}_{ij,k}=\mathbf{n}_{ij,k}^{\top}\mathbf{J}_{ij,k}
    =\mathbf{n}_{ij,k}^{\top}\frac{\partial\mathbf{e}_{ij,k}}
    {\partial\delta\boldsymbol{\xi}_{ij}}.
    \label{eq:point_residual_jacobian}
\end{equation}
Let $\mathcal{K}_{ij}$ denote the subset of gated correspondences that have a valid target normal; correspondences lacking a valid normal still participate in the point-to-point EM fit in Eqs.~\eqref{eq:responsibility}--\eqref{eq:sigma_mstep}, but are omitted from the information sum. Note that the outer product $\mathbf{j}_{ij,k}^{\top}\mathbf{j}_{ij,k}=\mathbf{J}_{ij,k}^{\top}\mathbf{n}_{ij,k}\mathbf{n}_{ij,k}^{\top}\mathbf{J}_{ij,k}$ is invariant to normal sign and contributes rank-one geometric sensitivity along $\mathbf{n}_{ij,k}$. We define the divergence-derived pose-information matrix as
\begin{equation}
    \mathcal{I}_{ij}(\mathbf{T}_{ij})=
    \frac{1}{\sigma_{ij}^2}
    \sum_{k\in\mathcal{K}_{ij}}\gamma_{ij,k}\mathbf{j}_{ij,k}^{\top}\mathbf{j}_{ij,k}.
    \label{eq:divergence_geo_info}
\end{equation}
To separate overall evidence strength from directional conditioning, we factor out the effective support $N_{ij}^{\mathrm{eff}}$ and define the normalized observability Grammian
\begin{equation}
    \overline{\mathbf{G}}_{ij}\triangleq
    \frac{1}{N_{ij}^{\mathrm{eff}}}
    \sum_{k\in\mathcal{K}_{ij}}\gamma_{ij,k}\mathbf{j}_{ij,k}^{\top}\mathbf{j}_{ij,k}.
    \label{eq:normalized_observability}
\end{equation}
Substituting Eqs.~\eqref{eq:global_inlier_probability}, \eqref{eq:divergence}, and~\eqref{eq:normalized_observability} into Eq.~\eqref{eq:divergence_geo_info} yields
\begin{equation}
    \mathcal{I}_{ij}(\mathbf{T}_{ij})
    =\frac{N_{ij}^{\mathrm{eff}}}{\sigma_{ij}^2}
    \overline{\mathbf{G}}_{ij}
    =\frac{N_{ij}^{\mathrm{all}}}{D_{ij}^{2}}
    \overline{\mathbf{G}}_{ij}.
    \label{eq:divergence_info_decomposition}
\end{equation}
Here, the scalar factor $N_{ij}^{\mathrm{all}}/D_{ij}^{2}$ captures the aggregate evidence strength, while $\overline{\mathbf{G}}_{ij}$ characterizes the directional distribution of geometric constraints. Consequently, a scan pair carries high information along a pose direction only when it exhibits both low metric divergence and strong geometric sensitivity along that direction. By construction, $\mathcal{I}_{ij}(\mathbf{T}_{ij})$ is symmetric positive semidefinite, with rank deficiency reflecting insufficient geometric observability.

\section{Metric-Divergence-Guided Refinement}
\label{sec:refinement}
\subsection{Region Extraction}
\label{subsection:region_extraction}

\begin{figure}[!t]
  \centering
  \includegraphics[width=1.0\linewidth]{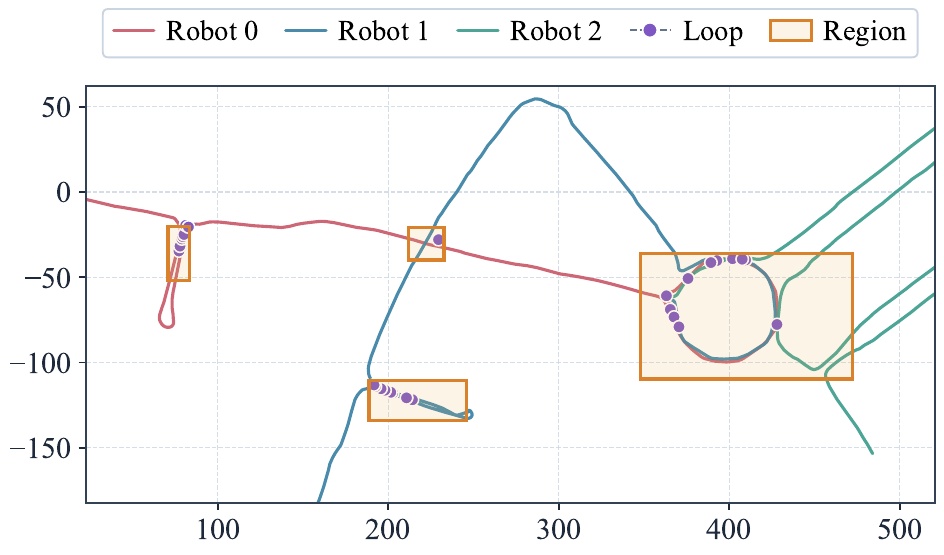}
  \caption{Region extraction on the Dormitory sequence. Spatial search proposes overlap candidates, which are subsequently verified by registration.}
  \label{fig:region}
\end{figure}

Given the coarsely aligned multi-session trajectories from preprocessing, region extraction proposes overlapping scan pairs directly from spatial proximity rather than restricting refinement to sparse loop-closure neighborhoods~\cite{lemonmapping} (Fig.~\ref{fig:region}).

Let $\mathbf{x}_i\in\mathbb{R}^3$ denote the position of keyframe $i$ and $\ell_i$ its cumulative traveled distance along its session trajectory. To account for residual drift that grows with path length, a pair of keyframes $(i,j)$ is proposed as a candidate association when
\begin{equation}
    \|\mathbf{x}_i-\mathbf{x}_j\|\leq
    \rho_{ij},\quad
    \rho_{ij}=\min\!\left(\rho_{\max},
    \rho_0+\kappa\sqrt{\ell_i^2+\ell_j^2}\right),
    \label{eq:adaptive_search_radius}
\end{equation}
where $\rho_0$ is the base search radius, $\kappa$ is the nominal drift rate, and $\rho_{\max}$ caps the search radius. Both inter-session pairs and non-local intra-session revisits are included; for intra-session pairs, the path-length difference $|\ell_i-\ell_j|$ replaces $\sqrt{\ell_i^2+\ell_j^2}$, and temporally adjacent pairs satisfying $|t_i-t_j|<\tau_{\mathrm{adj}}$ (with $t_i$ denoting the timestamp of pose $i$) are excluded.

The proposed pairs form a spatial candidate graph $\mathcal{G}_{s}=(\mathcal{V}_{s},\mathcal{E}_{s})$ whose connected components define candidate overlap regions. Because coarse trajectory alignment can place unobstructed and occluded viewpoints in proximity, spatial closeness alone does not guarantee shared geometry. We therefore validate each candidate region via point-cloud registration. Within each connected component of $\mathcal{G}_{s}$, we first apply Register Any Point (RAP)~\cite{rap} to align the constituent scans and obtain initial pose estimates. For each candidate edge $(i,j)\in\mathcal{E}_{s}$, the relative pose induced by RAP initializes pairwise GICP~\cite{gicp}. An edge is retained with refined transformation $\mathbf{T}_{ij}^{\mathrm{reg}}$ if GICP converges with a fitness score below $\tau_{\mathrm{ICP}}$. The validated edges define the registration graph $\mathcal{G}_{r}=(\mathcal{V}_{r},\mathcal{E}_{r})$, whose connected components form the verified overlap regions (Fig.~\ref{fig:region}).

\subsection{Spatial Bundle Adjustment}
\label{subsection:spatial_ba}

The spatial BA formulation follows LEMON-Mapping~\cite{lemonmapping}, using a spatial-window form. Each final subregion defines one BA problem containing all of its keyframe point clouds, initialized from the registration-aligned poses. Given these poses, points across scans are associated with shared planar features constructed with an initial voxel size of $v_{\mathrm{BA}}$. Let $\mathbf{T}_j=(\mathbf{R}_j,\mathbf{t}_j)$ denote the pose of scan $j$, and let $\mathbf{p}_{fjk}^{L}$ be its $k$-th point assigned to planar feature $f\in\mathcal{F}$ in the local LiDAR frame, with world-frame coordinates $\mathbf{p}_{fjk}=\mathbf{R}_j\mathbf{p}_{fjk}^{L}+\mathbf{t}_j$. Denoting the point count, centroid, and sample covariance of feature $f$ by $N_f$, $\bar{\mathbf{p}}_f$, and $\mathbf{A}_f$, respectively, regional BA solves
\begin{equation}
    \begin{aligned}
    \{\mathbf{T}_j^{\star}\}
    &=\operatorname*{arg\,min}_{\{\mathbf{T}_j\}}
    \sum_{f\in\mathcal{F}}\lambda_{\min}(\mathbf{A}_f),\\
    \mathbf{A}_f
    &=\frac{1}{N_f}\sum_{j,k}
    (\mathbf{p}_{fjk}-\bar{\mathbf{p}}_f)
    (\mathbf{p}_{fjk}-\bar{\mathbf{p}}_f)^{\top},
    \end{aligned}
    \label{eq:spatial_ba}
\end{equation}
where $\lambda_{\min}(\mathbf{A}_f)$ is the smallest eigenvalue of $\mathbf{A}_f$, and one pose per subproblem is fixed to eliminate gauge freedom. Upon convergence, the optimized poses yield refined pairwise transformations $\mathbf{T}_{ij}^{\mathrm{BA}}$ for all validated edges within the subregion.

Directly optimizing an entire connected component of $\mathcal{G}_{r}$, however, presents two difficulties. First, a verified overlap region may contain subregions linked only by narrow or weakly constrained transitions. Because pose error may accumulate unevenly across subregions, obtaining a consistent initial alignment is difficult, especially over large regions; the resulting initialization errors can degrade plane association and cause nonlinear BA to converge to poor local minima. Second, large connected components containing hundreds of keyframes incur substantial memory and computational cost. We therefore need to decompose large or weakly coupled overlap regions into smaller, better-conditioned subregions prior to BA refinement. Rather than partitioning regions purely by keyframe count, we introduce information-guided region splitting to cut along weak geometric boundaries while keeping strongly coupled keyframes together.

For every validated edge $(i,j)\in\mathcal{E}_{r}$, we evaluate the pre-BA information matrix at the registered relative pose:
\begin{equation}
    \boldsymbol{\Omega}_{ij}^{\mathrm{pre}}
    =\mathcal{I}_{ij}(\mathbf{T}_{ij}^{\mathrm{reg}}).
    \label{eq:pre_ba_information}
\end{equation}
To make rotational and translational entries commensurable, we apply the congruence scaling
\begin{equation}
    \widetilde{\boldsymbol{\Omega}}_{ij}
    =\mathbf{S}^{\top}\boldsymbol{\Omega}_{ij}^{\mathrm{pre}}\mathbf{S},
    \qquad
    \mathbf{S}=\operatorname{diag}(\ell_{\mathrm{ref}}^{-1}\mathbf{I}_3,\mathbf{I}_3),
    \label{eq:information_scaling}
\end{equation}
where $\ell_{\mathrm{ref}}$ is a fixed reference length. Edges with $\operatorname{tr}(\widetilde{\boldsymbol{\Omega}}_{ij})=0$ are discarded. For each remaining edge, let $\{\lambda_m\}_{m=1}^{6}$ denote the eigenvalues of $\widetilde{\boldsymbol{\Omega}}_{ij}$ and $a_m=\lambda_m/\sum_{n=1}^{6}\lambda_n$ their normalized spectrum. The effective rank~\cite{eff_rank} of $\widetilde{\boldsymbol{\Omega}}_{ij}$ (with $0\log0=0$) is
\begin{equation}
    r_{ij}^{\mathrm{eff}}=\exp\!\left(-\sum_{m=1}^{6}a_m\log a_m\right)\in[1,6],
    \label{eq:effective_rank}
\end{equation}
which approaches $1$ when a single direction dominates and equals $6$ for an isotropic matrix. We then define the scalar edge weight as
\begin{equation}
    w_{ij}=\frac{\operatorname{tr}(\widetilde{\boldsymbol{\Omega}}_{ij})}{6}
    \left(\frac{r_{ij}^{\mathrm{eff}}}{6}\right)^{\beta},
    \label{eq:information_edge_weight}
\end{equation}
where $\beta\in[0,1]$ penalizes directional concentration: the first factor measures the mean information per degree of freedom, while the second downweights edges whose information is concentrated in only a few directions.

The weighted edges form the information graph $\mathcal{G}^{I}=(\mathcal{V},\mathcal{E})$. For a candidate partition $\mathcal{P}=\{C_1,\ldots,C_M\}$ of a region, we quantify the relative coupling lost across partition boundaries using the normalized cut~\cite{ncut}:
\begin{equation}
    \operatorname{Ncut}(\mathcal{P})=
    \sum_{C\in\mathcal{P}}
    \frac{\displaystyle\sum_{\substack{(i,j)\in\mathcal{E}\\i\in C,\;j\notin C}}w_{ij}}
    {\displaystyle\sum_{i\in C}\sum_{j:(i,j)\in\mathcal{E}}w_{ij}}.
    \label{eq:info_ncut}
\end{equation}
Candidate partitions are generated by sweeping a threshold $\eta$ across the distinct edge weights in the region: removing edges with $w_{ij}\leq\eta$ yields connected components that define a partition $\mathcal{P}$ whenever at least two components are formed. Components with fewer than $n_{\min}^{\mathrm{BA}}$ keyframes are discarded, and among candidate thresholds that satisfy $\operatorname{Ncut}(\mathcal{P})\leq\tau_{\mathrm{cut}}$, we select the partition with the minimum normalized cut. This splitting step is applied recursively to any resulting component whose size exceeds $n_{\max}^{\mathrm{BA}}$, terminating when a component contains at most $n_{\max}^{\mathrm{BA}}$ keyframes or when no candidate threshold satisfies $\operatorname{Ncut}(\mathcal{P})\leq\tau_{\mathrm{cut}}$. Consequently, $n_{\max}^{\mathrm{BA}}$ triggers partitioning only when a genuinely weak boundary exists, preventing strongly coupled regions from being arbitrarily severed.

\begin{figure}[!t]
  \centering
  \includegraphics[width=1.0\linewidth]{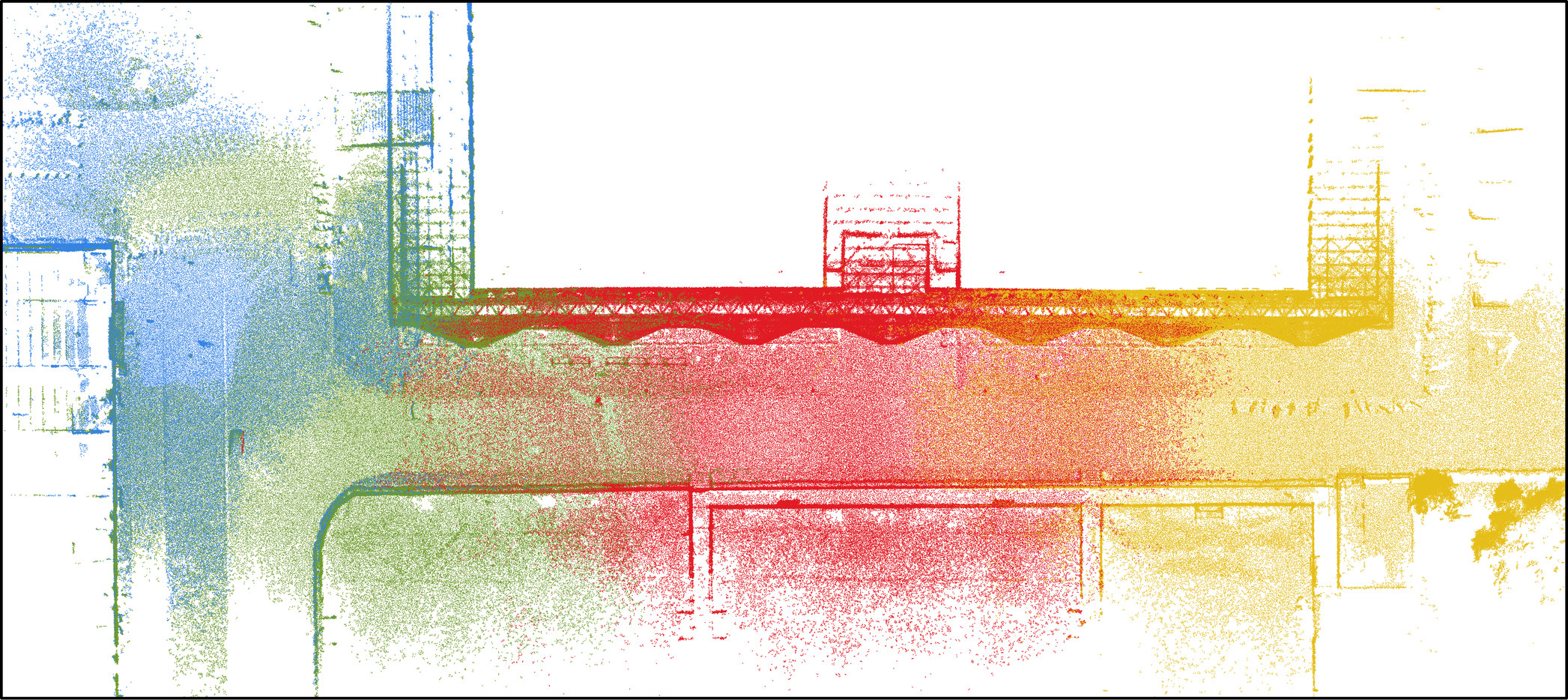}
  \caption{Information-guided splitting of a large overlap region. Each color denotes a subregion with internally strong geometric coupling.}
  \label{fig:region_split}
\end{figure}

As shown in Fig.~\ref{fig:region_split}, this procedure decomposes large overlap regions into well-constrained BA subproblems that are refined independently via Eq.~\eqref{eq:spatial_ba}.

\subsection{Divergence Pose Graph Optimization}
\label{subsection:divergence_pgo}

Because spatial BA optimizes each subregion independently and leaves non-overlapping trajectory segments unchanged, directly substituting the refined poses into the original trajectories would introduce boundary discontinuities. Divergence PGO reconciles the local BA refinements and propagates them across all sessions by solving a global pose graph over the complete trajectories.

Let $\mathcal{E}^{\mathrm{BA}}$ denote the set of validated pairwise relations within all final BA subregions, and let $\mathcal{E}^{\mathrm{odom}}$ denote consecutive intra-session odometry pairs $(i,i+1)$. Their union forms the candidate factor set
\begin{equation}
    \mathcal{E}^{\mathrm{post}}
    =\mathcal{E}^{\mathrm{BA}}\cup\mathcal{E}^{\mathrm{odom}}.
    \label{eq:post_ba_relation_set}
\end{equation}
Each pair $(i,j)\in\mathcal{E}^{\mathrm{post}}$ is assigned a single relative-pose measurement $\mathbf{T}_{ij}^{\mathrm{post}}$: pairs in $\mathcal{E}^{\mathrm{BA}}$ (including consecutive odometry pairs that fall inside a BA subregion) use the BA-refined transformation $\mathbf{T}_{ij}^{\mathrm{BA}}$, whereas pairs in $\mathcal{E}^{\mathrm{odom}}\setminus\mathcal{E}^{\mathrm{BA}}$ retain the preprocessing odometry measurement $\mathbf{T}_{i,i+1}^{\mathrm{odom}}$. At the selected measurement, we re-evaluate the post-BA information matrix:
\begin{equation}
    \boldsymbol{\Omega}_{ij}^{\mathrm{post}}
    =\mathcal{I}_{ij}(\mathbf{T}_{ij}^{\mathrm{post}}).
    \label{eq:post_ba_information}
\end{equation}

To ensure that only geometrically reliable constraints enter the global graph, $\boldsymbol{\Omega}_{ij}^{\mathrm{post}}$ is accepted only if the pair passes both a divergence gate ($D_{ij}\leq\tau_D$) and a minimum-support gate ($N_{ij}^{\mathrm{eff}}\geq N_{\min}^{\mathrm{eff}}$). Because $\boldsymbol{\Omega}_{ij}^{\mathrm{post}}$ is positive semidefinite and may be rank-deficient when geometric constraints are weak along certain pose directions, we normalize it via $\mathbf{S}$ in Eq.~\eqref{eq:information_scaling}, compute its eigendecomposition, and retain only the observable eigenmodes:
\begin{equation}
    \mathcal{O}_{ij}=\left\{m:\lambda_m>
    \epsilon_{\mathrm{obs}}\lambda_{\max}\right\},
    \label{eq:observable_modes}
\end{equation}
where $\epsilon_{\mathrm{obs}}$ is a relative observability threshold. Denoting the retained eigenvectors and eigenvalues by $\mathbf{U}_{ij,\mathcal{O}}\in\mathbb{R}^{6\times|\mathcal{O}_{ij}|}$ and $\boldsymbol{\Lambda}_{ij,\mathcal{O}}\in\mathbb{R}^{|\mathcal{O}_{ij}|\times|\mathcal{O}_{ij}|}$, and defining the local-coordinate pose error $\boldsymbol{\xi}_{ij}=\operatorname{Log}((\mathbf{T}_{ij}^{\mathrm{post}})^{-1}\mathbf{T}_{ij}^{\mathrm{cur}})^{\vee}$ with scaled coordinates $\widetilde{\boldsymbol{\xi}}_{ij}=\mathbf{S}^{-1}\boldsymbol{\xi}_{ij}$, we formulate the $|\mathcal{O}_{ij}|$-dimensional rank-adaptive factor residual
\begin{equation}
    \mathbf{e}_{ij}^{\mathrm{fac}}
    =\boldsymbol{\Lambda}_{ij,\mathcal{O}}^{1/2}
    \mathbf{U}_{ij,\mathcal{O}}^{\top}
    \widetilde{\boldsymbol{\xi}}_{ij}.
    \label{eq:observable_factor_residual}
\end{equation}
Full-rank relations ($|\mathcal{O}_{ij}|=6$) enforce the complete 6DoF quadratic cost, whereas partially observable relations constrain only the well-conditioned subspace without injecting artificial priors along weakly observable directions. If a candidate edge fails the divergence/support gates or yields an empty observable set $\mathcal{O}_{ij}$, it is discarded if $(i,j)\in\mathcal{E}^{\mathrm{BA}}\setminus\mathcal{E}^{\mathrm{odom}}$, or retained with a fixed fallback covariance around $\mathbf{T}_{ij}^{\mathrm{post}}$ if $(i,j)\in\mathcal{E}^{\mathrm{odom}}$ to preserve trajectory connectivity.

We optimize the resulting global pose graph in GTSAM~\cite{gtsam} with one anchor pose per connected component, propagating the local BA refinements smoothly across the complete multi-session trajectories.

\section{Experiments}
\subsection{Experiment Setup}

\begin{table*}[t]
  \centering
  \caption{Dataset overview.}
  \label{table:dataset_overview}
  \begin{threeparttable}
  \footnotesize
  \renewcommand{\arraystretch}{0.92}
  \setlength{\tabcolsep}{3pt}
  \begin{tabular*}{\textwidth}{@{\extracolsep{\fill}}lllccc@{}}
    \toprule
    Dataset &
    Sequence &
    Selected Recordings &
    \makecell{No. of \\ Sessions} &
    \makecell{Trajectory \\ Length (m)} &
    LiDAR \\
    \midrule
    \multirow{3}{*}{MCD~\cite{mcd}}
        & KTH  & \texttt{kth\_day\_06}, \texttt{kth\_day\_09}, \texttt{kth\_day\_10} & 3 & 3393 & Ouster OS1-64 \\
        & NTU  & \texttt{ntu\_night\_04}, \texttt{ntu\_night\_08}, \texttt{ntu\_night\_13} & 3 & 5111 & Ouster OS1-128 \\
        & TUHH & \texttt{tuhh\_day\_02}, \texttt{tuhh\_day\_03}, \texttt{tuhh\_day\_04} & 3 & 2181 & Ouster OS1-64 \\
    \midrule
    \multirow{3}{*}{Oxford~\cite{oxford}}
        & Blenheim Palace & \texttt{blenheim-palace-\{01,02,05\}} & 3 & 1233 & \multirow{3}{*}{Hesai QT64} \\
        & Christ Church   & \texttt{christ-church-\{02,03,05\}} & 3 & 1724 &  \\
        & Keble College   & \texttt{keble-college-\{02,04,05\}} & 3 & 1782 &  \\
    \midrule
    \multirow{3}{*}{S3E~\cite{s3e}}
        & Campus    & \texttt{S3E\_Campus\_Road\_1} (\texttt{Alpha}, \texttt{Bob}, \texttt{Carol}) & 3 & 2989 & \multirow{3}{*}{Velodyne VLP-16} \\
        & Dormitory & \texttt{S3E\_Dormitory\_1} (\texttt{Alpha}, \texttt{Bob}, \texttt{Carol}) & 3 & 2168 &  \\
        & Library   & \texttt{S3E\_Library\_1} (\texttt{Alpha}, \texttt{Bob}, \texttt{Carol}) & 3 & 1566 &  \\
    \midrule
    \multirow{3}{*}{LVIG~\cite{lvig}}
        & Town    & \texttt{AMtown02} & 3 (Split) & 4929 & \multirow{3}{*}{Livox Avia} \\
        & Airport & \texttt{HKairport\_GNSS02} & 2 (Split) & 2057 &  \\
        & Island  & \texttt{HKisland\_GNSS02} & 2 (Split) & 1884 &  \\
    \midrule
    \multirow{3}{*}{GEODE~\cite{geode}}
        & Offroad & \texttt{Offroad1} ($\alpha$), \texttt{Offroad2} ($\beta$), \texttt{Offroad3} ($\gamma$) & 3 & 1590 & \multirow{3}{*}{\makecell{VLP-16 ($\alpha$), \\ OS1-64 ($\beta$), \\ Livox Avia ($\gamma$)}} \\
        & \multirow{2}{*}{Tunneling Tunnel} & \texttt{Tunneling\_tunnel3} ($\alpha$), \texttt{Tunneling\_tunnel2} ($\beta$), & \multirow{2}{*}{3} & \multirow{2}{*}{578} &  \\
        &  & \texttt{Tunneling\_tunnel1} ($\gamma$) &  &  &  \\
    \midrule
    \multirow{3}{*}{Self}
        & Campus-East   & \texttt{Drone0}, \texttt{Drone1}, \texttt{Drone2} & 3 & 2227 & \multirow{3}{*}{Livox Mid-360} \\
        & Crescent-Bldg & \texttt{Drone0}, \texttt{Drone1} & 2 & 1185 &  \\
        & Staging-Yard  & \texttt{Drone0}, \texttt{Drone1}, \texttt{Drone2}, \texttt{Drone3}, \texttt{Drone4}, \texttt{Drone5} & 6 & 2995 &  \\
    \bottomrule
  \end{tabular*}
  \begin{tablenotes}[flushleft]
    \footnotesize
    \item Trajectory length is summed over all sessions, except for LVIG, where it denotes the original unsplit trajectory length.
  \end{tablenotes}
  \end{threeparttable}
\end{table*}

\begin{table}[t]
  \centering
  \caption{Parameter settings.}
  \label{table:parameters}
  \begin{threeparttable}
  \footnotesize
  \renewcommand{\arraystretch}{0.95}
  \setlength{\tabcolsep}{2pt}
  \begin{tabular*}{\columnwidth}{@{\extracolsep{\fill}}llc@{}}
    \toprule
    Stage &
    Parameter &
    Value \\
    \midrule
    \multirow{4}{*}{Metric Divergence}
        & $v_{\mathrm{div}}$ & $0.05\,\mathrm{m}$ \\
        & $\tau_r$ & $1.50\,\mathrm{m}$ \\
        & $\sigma_{\min}$ & $0.02\,\mathrm{m}$ \\
        & $K$ & $20$ \\
    \midrule
    \multirow{3}{*}{Region Extraction}
        & $(\rho_0,\kappa,\rho_{\max})$ & $(2.5\,\mathrm{m},1\%,30\,\mathrm{m})$ \\
        & $\tau_{\mathrm{adj}}$ & $20\,\mathrm{s}$ \\
        & $\tau_{\mathrm{ICP}}$ & $1.0$ \\
    \midrule
    \multirow{5}{*}{Spatial BA}
        & $\ell_{\mathrm{ref}}$ & $10\,\mathrm{m}$ \\
        & $\beta$ & $0.5$ \\
        & $\tau_{\mathrm{cut}}$ & $0.06$ \\
        & $v_{\mathrm{BA}}$ & $1.5\,\mathrm{m}$ \\
        & $(n_{\min}^{\mathrm{BA}},n_{\max}^{\mathrm{BA}})$ & $(20,\,120)$ \\
    \midrule
    \multirow{2}{*}{Divergence PGO}
        & $(\tau_D,N_{\min}^{\mathrm{eff}})$ & $(0.75\,\mathrm{m},\,0.05N_{ij}^{\mathrm{all}})$ \\
        & $\epsilon_{\mathrm{obs}}$ & $10^{-3}$ \\
    \bottomrule
  \end{tabular*}
  \end{threeparttable}
\end{table}

\begin{figure}[t]
  \centering
  \includegraphics[width=\linewidth]{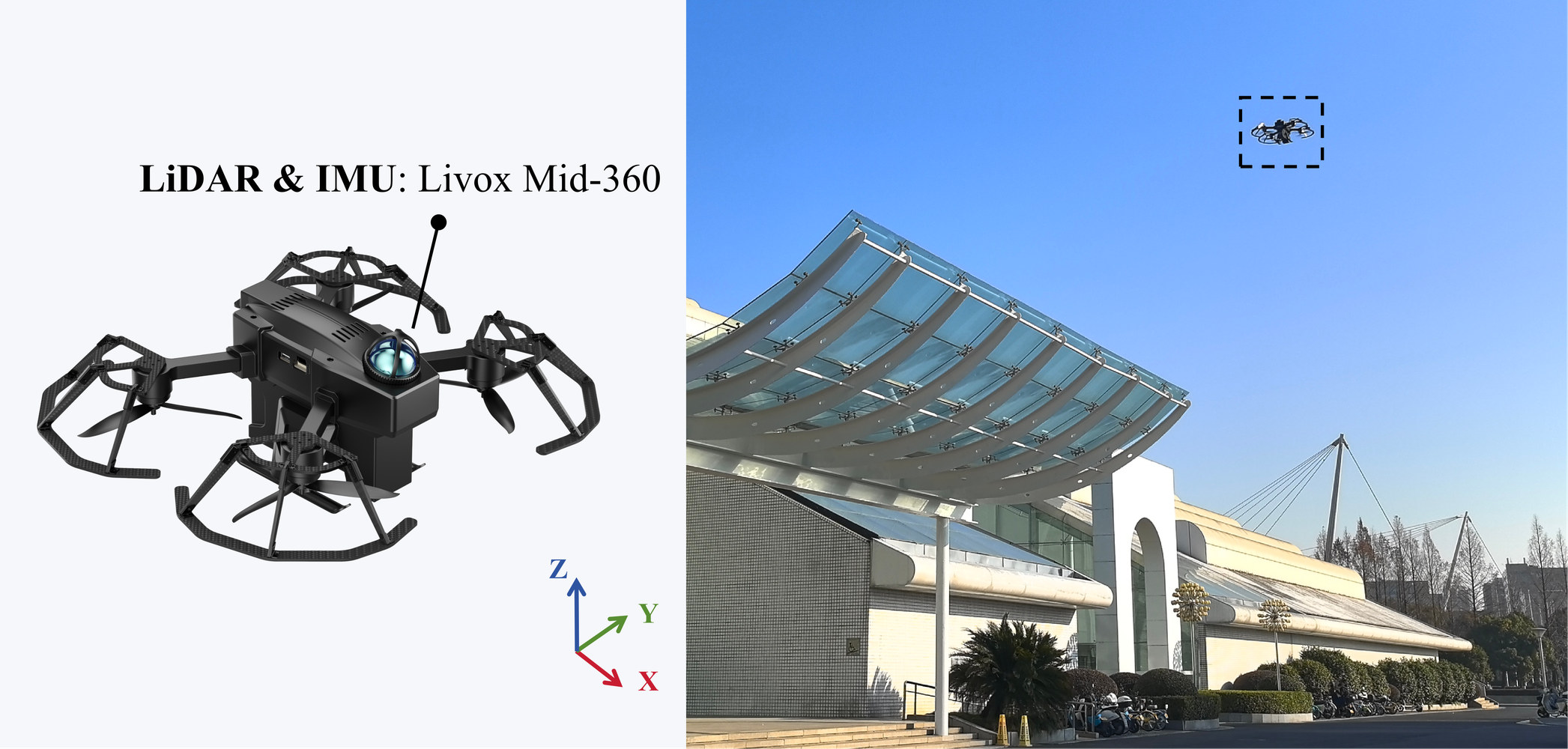}
  \caption{Data acquisition platform for the self-collected dataset. \textbf{Left}: quadrotor platform. \textbf{Right}: outdoor data collection of the \textit{Crescent-Bldg} sequence.}
  \label{fig:collection_platform}
\end{figure}

We evaluate DIVE-Mapping on five public datasets---MCD~\cite{mcd}, Oxford Spires~\cite{oxford} (hereafter Oxford), S3E~\cite{s3e}, MARS-LVIG~\cite{lvig} (hereafter LVIG), and GEODE~\cite{geode}---as well as a self-collected dataset, spanning five representative LiDAR sensor types in total (Table~\ref{table:dataset_overview}). Because only a subset of recordings is used from each public benchmark, Table~\ref{table:dataset_overview} lists the exact recordings selected for every sequence. On LVIG, each selected single-session recording is partitioned into multiple sessions with an overlap of approximately $120\,\mathrm{m}$ between consecutive sessions. GEODE is a heterogeneous multi-robot dataset from which we select the \textit{Offroad} and \textit{Tunneling Tunnel} sequences; in both sequences, the three sessions (\texttt{robot0}, \texttt{robot1}, and \texttt{robot2}) correspond to the $\alpha$ (Velodyne VLP-16), $\beta$ (Ouster OS1-64), and $\gamma$ (Livox Avia) sensor configurations, respectively. The self-collected dataset was acquired across multiple flights of a quadrotor equipped with a Livox Mid-360 LiDAR (Fig.~\ref{fig:collection_platform}). More experimental setups and visualizations are available in the accompanying multimedia video.

Table~\ref{table:parameters} lists the parameters of DIVE-Mapping; unless otherwise noted, identical values are used across all datasets. The EM solver is initialized with $\pi_{ij}^{\mathrm{cond}}=0.5$ and $\sigma_{ij}=1.4826\,\operatorname{median}_k(r_{ij,k})$, and terminates after at most 50 iterations or when changes in both parameters fall below $10^{-6}$. In Divergence PGO, each connected component is anchored at its first pose, and odometry edges that use the fallback model are assigned an isotropic covariance of $10^{-4}\mathbf{I}_6$.

We benchmark our method against two representative multi-robot SLAM systems (DiSCo-SLAM~\cite{disco-slam}, DCL-SLAM~\cite{dclslam}), one complete and lifelong SLAM method (Voxel-SLAM~\cite{voxelslam}), and three map-merging and optimization baselines (HBA~\cite{hba}, LAMM~\cite{lamm}, and LEMON-Mapping~\cite{lemonmapping}). DiSCo-SLAM, DCL-SLAM, and Voxel-SLAM are evaluated using their complete native pipelines, whereas HBA, LAMM, LEMON-Mapping, and our method share the same precomputed LiDAR--inertial odometry trajectories (LIO-SAM~\cite{liosam} on S3E and FAST-LIO2~\cite{fastlio2} on all other datasets). For DCL-SLAM, which supports both LIO-SAM and FAST-LIO2 front ends, we select the matching front end on each dataset; within each dataset, shared physical parameters are aligned across the different front ends while method-specific parameters follow the recommended or default settings.

Because the open-source HBA implementation operates on a single trajectory, we adapt it to multi-session mapping following the hierarchical global BA strategy of Voxel-SLAM~\cite{voxelslam}: initialized from our coarsely aligned preprocessing trajectories, we construct a local HBA hierarchy for each session, jointly optimize the top-layer submaps across connected sessions, and execute a final PGO combining local and global BA constraints with odometry factors.

All methods are implemented in C++ under ROS~\cite{ros} and evaluated on a desktop workstation equipped with an Intel Core i7-10700KF CPU (3.80 GHz) and 64 GB of RAM.

\subsection{Comparative Study}

\begin{figure*}[!t]
  \centering
  \includegraphics[width=1.0\textwidth]{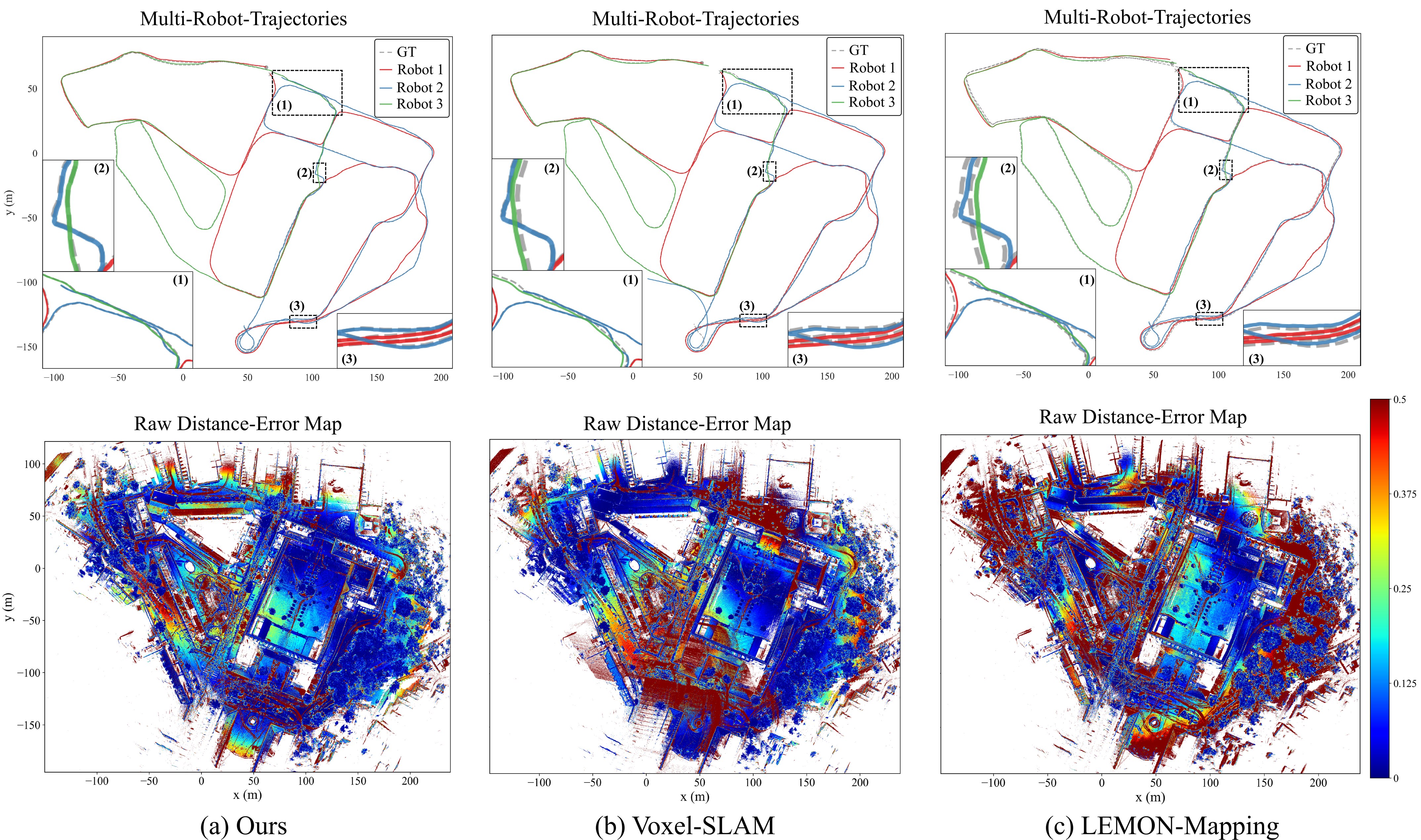}
  \caption{Qualitative comparison on the KTH sequence. From left to right: our method, Voxel-SLAM~\cite{voxelslam}, and LEMON-Mapping~\cite{lemonmapping}. \textbf{Top}: multi-session trajectories, with enlarged views of three representative regions. \textbf{Bottom}: MapEval~\cite{mapeval} raw distance-error maps, where each reconstructed-map point is colored by its nearest-neighbor distance to the ground-truth map, truncated at $0.5\,\mathrm{m}$ for visualization. The error maps further demonstrate that our method achieves substantially lower and more spatially uniform reconstruction errors across the entire scene.}
  \label{fig:compare}
\end{figure*}

\begin{figure*}[t]
  \centering
  \includegraphics[width=\textwidth]{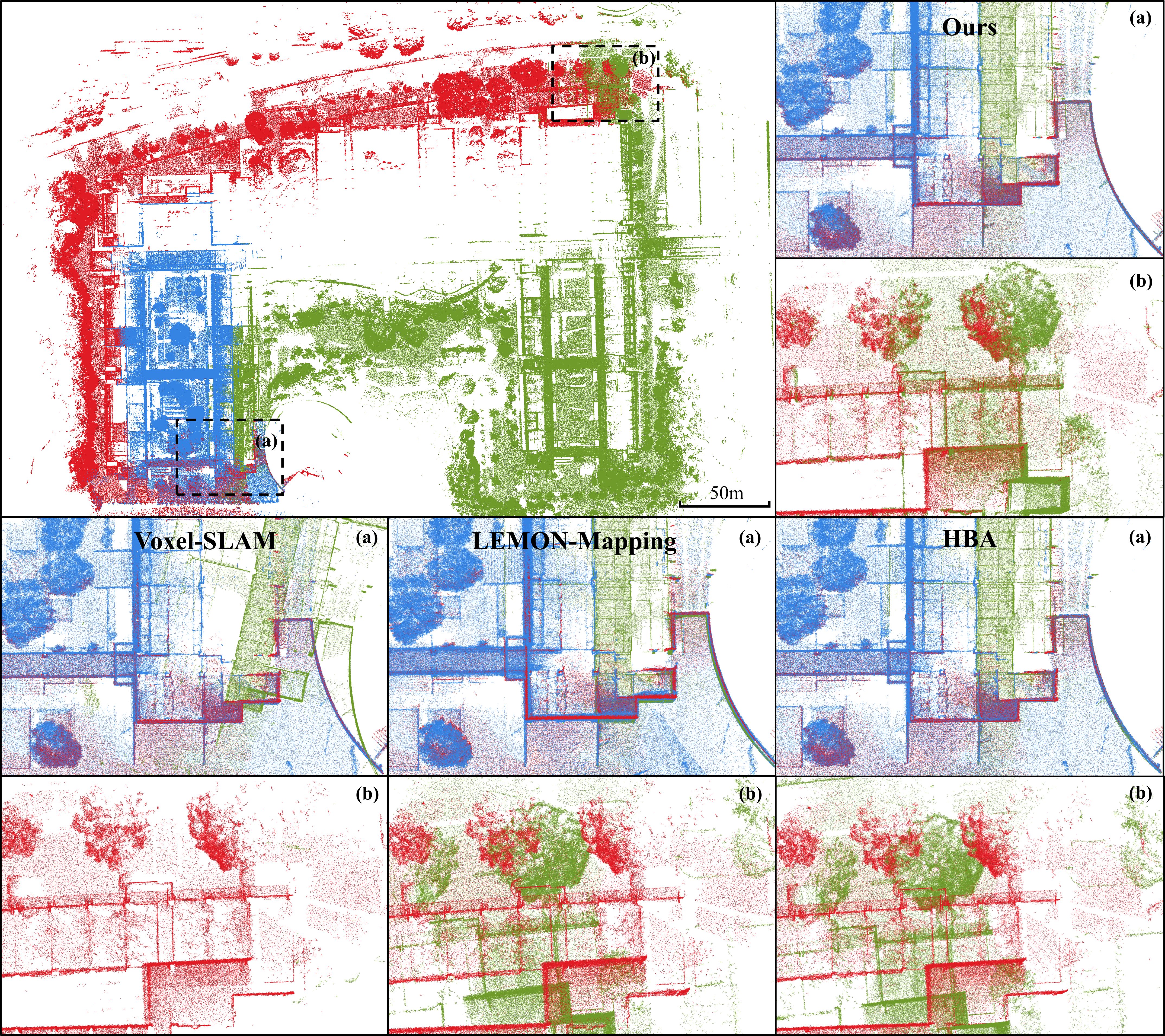}
  \caption{Map detail comparison on \textit{Campus-East}. \textbf{Upper left}: our reconstructed map, with colors denoting the three sessions. \textbf{Upper right}: enlarged views of regions (a) and (b) from our method. \textbf{Bottom}: corresponding views from Voxel-SLAM, LEMON-Mapping, and HBA (left to right). In \textbf{region (a)}, where baselines are mostly aligned (aside from local skew in Voxel-SLAM), our method yields noticeably thinner and sharper planar structures, closely matching a single-pass reconstruction. In \textbf{region (b)}, despite the absence of loop closures, low overlap, and large accumulated drift, our region extraction establishes reliable data associations to achieve crisp cross-session alignment, whereas the baselines suffer from severe misalignment or drift out of view.}
  \label{fig:map_details}
\end{figure*}

\subsubsection{\textbf{Localization Evaluation}}

We first evaluate multi-session trajectory accuracy across all 14 sequences of the five public datasets with ground-truth trajectories.

\begin{table*}[t]
  \centering
  \caption{Translational ATE RMSE comparison (m).}
  \label{table:rmse_compare}
  \begin{threeparttable}
  \small
  \renewcommand{\arraystretch}{0.92}
  \renewcommand{\resultboxwidth}{4.3em}
  \setlength{\tabcolsep}{3pt}
  \begin{tabular*}{\textwidth}{@{\extracolsep{\fill}}llccccccc}
    \toprule
    \multirow{2}{*}{Dataset} & \multirow{2}{*}{Sequence} & \multicolumn{3}{c}{Multi-robot/Lifelong SLAM} & \multicolumn{3}{c}{Map Merging/Optimization} & \multirow{2}{*}{Ours} \\
    \cmidrule(lr){3-5}\cmidrule(lr){6-8}
     & & \makecell{DiSCo-SLAM} & \makecell{DCL-SLAM} & \makecell{Voxel-SLAM} & HBA & LAMM & \makecell{LEMON-Mapping} & \\
    \midrule
    \multirow{3}{*}{MCD~\cite{mcd}}
        & KTH  & \texttimes & 5.610 & 2.911 & \secondc{1.237} & \texttimes & 1.323 & \firstc{0.6074} \\
        & NTU  & \texttimes & 3.704 & 6.850 & 1.723 & 2.262 & \secondc{1.449} & \firstc{1.029} \\
        & TUHH & 0.9712 & 13.95 & 0.8897 & \secondc{0.7994} & 1.306 & 0.8926 & \firstc{0.7694} \\
    \midrule 
    \multirow{3}{*}{Oxford~\cite{oxford}}
        & Blenheim Palace & 2.546 & 2.398 & 0.7380 & \secondc{0.06162} & 0.3984 & 1.131 & \firstc{0.05425} \\
        & Christ Church   & 15.39 & 23.48 & \secondc{0.1291} & 0.1447 & 0.3431 & \texttimes & \firstc{0.05163} \\
        & Keble College   & 0.3698 & 7.580 & \secondc{0.1415} & 0.1499 & 0.2761 & 0.4395 & \firstc{0.1048} \\
    \midrule
    \multirow{3}{*}{S3E~\cite{s3e}}
        & Campus    & \texttimes & 4.469 & 5.689 & 5.918 & 5.438 & \secondc{3.829} & \firstc{2.473} \\
        & Dormitory & \texttimes & \texttimes & \secondc{1.628} & 2.491 & \texttimes & 3.456 & \firstc{1.084} \\
        & Library   & 8.585 & \secondc{1.158} & \texttimes & 3.227 & 4.901 & 1.398 & \firstc{0.9495} \\
    \midrule
    \multirow{3}{*}{LVIG~\cite{lvig}}
        & Town    & \texttimes & \texttimes & 1.350 & 8.438 & \texttimes & \secondc{1.290} & \firstc{1.056} \\
        & Airport & \texttimes & 0.6608 & \secondc{0.6406} & 1.736 & 1.413 & 1.303 & \firstc{0.6047} \\
        & Island  & \texttimes & \texttimes & \secondc{0.5409} & 0.9112 & \texttimes & 0.8014 & \firstc{0.4446} \\
    \midrule
    \multirow{2}{*}{GEODE~\cite{geode}}
        & Offroad & \texttimes & 24.28 & \texttimes & \secondc{0.547} & 3.105 & 1.883 & \firstc{0.3183} \\
        & Tunneling Tunnel & \texttimes & \secondc{4.174} & 14.85 & 6.625 & 6.156 & 6.626 & \firstc{0.7497} \\
    \bottomrule
  \end{tabular*}
  \begin{tablenotes}[flushleft]
    \footnotesize
    \item \texttimes: The jointly evaluated translational ATE RMSE exceeds $50\,\mathrm{m}$.
  \end{tablenotes}
  \end{threeparttable}
\end{table*}

Table~\ref{table:rmse_compare} reports the translational ATE root-mean-square error (RMSE). For each sequence, all estimated session trajectories are timestamp-synchronized, merged, and jointly aligned to the ground truth via a single rigid $\mathrm{SE}(3)$ transformation without scale correction.

DIVE-Mapping succeeds on all 14 sequences and achieves the lowest ATE RMSE throughout, outperforming both full multi-robot SLAM pipelines and map-merging baselines driven by the same odometry. Compared with HBA, which starts from the exact same coarsely aligned preprocessing trajectories, our method reduces the per-sequence ATE RMSE by an average of $51.5\%$ across the 14 sequences. Compared with LEMON-Mapping, which shares the same spatial BA formulation but relies on loop-centered windows and heuristic PGO weights, our method reduces the ATE RMSE by an average of $53.3\%$ across the 13 jointly successful sequences and avoids divergence on \textit{Christ Church}. Compared with Voxel-SLAM, a state-of-the-art complete and lifelong SLAM system that combines PGO with global BA, our method reduces the ATE RMSE by an average of $48.9\%$ across the 12 jointly successful sequences and avoids failure on \textit{Library} and \textit{Offroad}. On the heterogeneous GEODE sequences, where sessions are acquired with three distinct LiDAR types, our method achieves $0.3183\,\mathrm{m}$ on \textit{Offroad} and $0.7497\,\mathrm{m}$ on \textit{Tunneling Tunnel}, substantially outperforming all baselines and demonstrating that DIVE-Mapping generalizes across heterogeneous sensors without sensor-specific retuning.

The top row of Fig.~\ref{fig:compare} compares the estimated trajectories of our method, Voxel-SLAM, and LEMON-Mapping on \textit{KTH}. As shown in the enlarged views, our trajectories adhere more closely to the ground truth around turns in regions (1) and (2) and along the straight corridor in region (3).

\subsubsection{\textbf{Mapping Quality Evaluation}}

We next evaluate the geometric quality of the reconstructed maps on representative sequences with and without ground-truth point clouds.

On MCD~\cite{mcd}, Oxford~\cite{oxford}, and LVIG~\cite{lvig}, which provide high-resolution ground-truth maps for evaluating geometric fidelity, we follow the MapEval~\cite{mapeval} protocol to compute average Wasserstein distance (AWD) and Chamfer distance (CD) for geometric agreement, accuracy (AC) for correspondence errors, completeness (COM) for map coverage, and spatial consistency score (SCS) for the spatial consistency of local errors. All maps are downsampled to $0.05\,\mathrm{m}$; AC (reported as correspondence RMSE) and COM (reported as percentage of covered ground-truth points) use a $0.5\,\mathrm{m}$ truncation threshold, while AWD and SCS are evaluated on $3.0\,\mathrm{m}$ voxels containing at least 100 points per map.

\begin{table}[t]
  \centering
  \caption{Map quality comparison with ground-truth maps.}
  \label{table:map_compare}
  \begin{threeparttable}
  \footnotesize
  \renewcommand{\arraystretch}{0.92}
  \setlength{\tabcolsep}{2pt}
  \begin{tabular*}{\columnwidth}{@{\extracolsep{\fill}}lccccc}
    \toprule
    Method & \makecell{AWD(m) $\downarrow$} & \makecell{CD(m) $\downarrow$} & \makecell{AC(m) $\downarrow$} & SCS $\downarrow$ & \makecell{COM(\%) $\uparrow$} \\
    \midrule
    \multicolumn{6}{@{}l@{}}{\textit{KTH}} \\
    \midrule
    DiSCo-SLAM & 1.490 & 19.234 & 0.281 & 0.375 & 18.58 \\
    DCL-SLAM & 1.233 & 3.473 & 0.284 & \secondc{0.373} & 51.21 \\
    Voxel-SLAM & \secondc{0.646} & 0.738 & 0.232 & 0.621 & \secondc{84.12} \\
    HBA & 0.693 & \secondc{0.693} & \firstc{0.191} & 0.669 & 82.34 \\
    LAMM & 1.435 & 19.926 & 0.284 & \firstc{0.355} & 24.89 \\
    LEMON-Mapping & 0.656 & 0.916 & 0.260 & 0.603 & 73.36 \\
    Ours & \firstc{0.529} & \firstc{0.637} & \secondc{0.221} & 0.429 & \firstc{86.76} \\
    \midrule
    \multicolumn{6}{@{}l@{}}{\textit{Blenheim Palace}} \\
    \midrule
    DiSCo-SLAM & 0.577 & 1.794 & 0.252 & 0.836 & 81.53 \\
    DCL-SLAM & 1.100 & 2.438 & 0.277 & 0.803 & 80.21 \\
    Voxel-SLAM & 0.607 & 1.190 & 0.261 & 0.796 & \secondc{85.10} \\
    HBA & \secondc{0.461} & \secondc{1.084} & \secondc{0.186} & 0.998 & 82.61 \\
    LAMM & 0.586 & 1.188 & 0.258 & 0.790 & 84.60 \\
    LEMON-Mapping & 0.583 & 1.233 & 0.239 & \secondc{0.682} & 83.33 \\
    Ours & \firstc{0.323} & \firstc{0.815} & \firstc{0.0968} & \firstc{0.615} & \firstc{88.44} \\
    \midrule
    \multicolumn{6}{@{}l@{}}{\textit{Island}} \\
    \midrule
    DiSCo-SLAM & --- & --- & --- & --- & --- \\
    DCL-SLAM & 1.149 & 37.029 & 0.303 & \firstc{0.472} & 6.43 \\
    Voxel-SLAM & 0.451 & 0.679 & 0.250 & 0.538 & 94.70 \\
    HBA & 0.426 & 0.613 & \firstc{0.166} & 0.655 & \secondc{99.14} \\
    LAMM & 1.327 & 86.448 & 0.298 & \secondc{0.489} & 1.71 \\
    LEMON-Mapping & \secondc{0.360} & \secondc{0.546} & 0.233 & 0.536 & 97.88 \\
    Ours & \firstc{0.261} & \firstc{0.365} & \secondc{0.179} & 0.541 & \firstc{99.51} \\
    \bottomrule
  \end{tabular*}
  \begin{tablenotes}[flushleft]
    \footnotesize
    \item ---: Not applicable.
  \end{tablenotes}
  \end{threeparttable}
\end{table}

As shown in Table~\ref{table:map_compare}, DIVE-Mapping achieves the best AWD, CD, and COM on all three sequences; for AC, it achieves the best accuracy on \textit{Blenheim Palace} and ranks second to HBA on \textit{KTH} and \textit{Island}. DiSCo-SLAM is omitted (``---'') on \textit{Island} because severe trajectory drift prevents it from producing a valid map. Our method also achieves the lowest SCS on \textit{Blenheim Palace}; although LAMM and DCL-SLAM report lower SCS on \textit{KTH} and \textit{Island}, their low completeness ($1.71\%$--$51.21\%$) and large AWD and CD values indicate poorer overall reconstruction quality. Their favorable SCS reflects the consistency of local errors without accounting for the limited map completeness. Consistent with these metrics, the point-to-map error maps in the bottom row of Fig.~\ref{fig:compare} show that our map eliminates the large high-error regions visible in Voxel-SLAM and LEMON-Mapping, particularly in the lower part of the map.

For S3E~\cite{s3e} and our self-collected dataset, which lack ground-truth point clouds, we evaluate multi-session map quality by measuring cross-session surface sharpness within overlapping regions. To compare all methods over the same fixed spatial domain, we first build a reference multi-session map on a $1.0\,\mathrm{m}$ voxel grid to identify where sessions actually overlap: on S3E, this reference map is formed by aligning each session's odometry scans to the ground-truth trajectory, whereas on the self-collected sequences without ground-truth trajectories, it is formed using our final Divergence PGO poses. From this reference map, we extract the fixed set of reference overlap voxels $\mathcal{U}_{\mathrm{ref}}$ containing at least 10 points in total from at least two sessions, and record the set of contributing sessions $\mathcal{S}_u$ for each $u\in\mathcal{U}_{\mathrm{ref}}$.

To evaluate method $m$ on this common domain, its multi-session map is rigidly aligned to the reference via a single $\mathrm{SE}(3)$ transformation. A reference voxel $u\in\mathcal{U}_{\mathrm{ref}}$ belongs to method $m$'s covered overlap set $\mathcal{U}_m\subseteq\mathcal{U}_{\mathrm{ref}}$ if the aligned map contains at least one point from every session in $\mathcal{S}_u$ and at least 10 points overall within $u$, yielding the overlap coverage
\begin{equation}
    C_m^{\mathrm{ov}}=100\,
    \frac{|\mathcal{U}_m|}{|\mathcal{U}_{\mathrm{ref}}|}\,\%.
    \label{eq:map_overlap_coverage}
\end{equation}
Within each covered voxel $u\in\mathcal{U}_m$, we then perform PCA\cite{pca} on the pooled points from $\mathcal{S}_u$ with ordered eigenvalues $\lambda_{1,u}\leq\lambda_{2,u}\leq\lambda_{3,u}$, and report the mean surface thickness $\sqrt{\lambda_{1,u}}$ and mean planarity $1-\lambda_{1,u}/(\lambda_{1,u}+\lambda_{2,u}+\lambda_{3,u})$. Note that on the self-collected sequences, our method's coverage is $100\%$ by construction (since its poses define $\mathcal{U}_{\mathrm{ref}}$) and is omitted (``---'') in Table~\ref{table:map_compare_no_gt}; likewise, when $C_m^{\mathrm{ov}}=0\%$ ($\mathcal{U}_m=\emptyset$), as for LAMM on \textit{Campus-East}, thickness and planarity are undefined and omitted (``---'').

\begin{table}[t]
  \centering
  \caption{Map quality comparison without ground-truth maps.}
  \label{table:map_compare_no_gt}
  \begin{threeparttable}
  \footnotesize
  \renewcommand{\arraystretch}{0.92}
  \setlength{\tabcolsep}{2pt}
  \begin{tabular*}{\columnwidth}{@{\extracolsep{\fill}}lccc}
    \toprule
    Method & \makecell{Thickness(m) $\downarrow$} & Planarity $\uparrow$ & $C^{\mathrm{ov}}$(\%) $\uparrow$ \\
    \midrule
    \multicolumn{4}{@{}l@{}}{\textit{Dormitory}} \\
    \midrule
    DiSCo-SLAM & 0.140 & 0.884 & 3.32 \\
    DCL-SLAM & \firstc{0.102} & \firstc{0.916} & 6.47 \\
    Voxel-SLAM & 0.116 & 0.903 & \secondc{49.55} \\
    HBA & 0.134 & 0.884 & 32.68 \\
    LAMM & 0.132 & 0.889 & 3.38 \\
    LEMON-Mapping & 0.122 & 0.900 & 48.29 \\
    Ours & \secondc{0.106} & \secondc{0.915} & \firstc{70.66} \\
    \midrule
    \multicolumn{4}{@{}l@{}}{\textit{Campus-East}} \\
    \midrule
    DiSCo-SLAM & 0.124 & 0.904 & 16.68 \\
    DCL-SLAM & 0.137 & 0.919 & 25.71 \\
    Voxel-SLAM & \firstc{0.089} & \firstc{0.933} & 53.49 \\
    HBA & \secondc{0.093} & 0.930 & \firstc{75.18} \\
    LAMM & --- & --- & 0.00 \\
    LEMON-Mapping & 0.124 & 0.902 & \secondc{62.97} \\
    Ours & \firstc{0.089} & \secondc{0.932} & --- \\
    \midrule
    \multicolumn{4}{@{}l@{}}{\textit{Crescent-Bldg}} \\
    \midrule
    DiSCo-SLAM & 0.147 & 0.885 & 30.73 \\
    DCL-SLAM & 0.189 & 0.846 & 14.03 \\
    Voxel-SLAM & 0.131 & 0.898 & 54.59 \\
    HBA & \secondc{0.085} & \secondc{0.941} & \firstc{83.84} \\
    LAMM & 0.126 & 0.910 & 10.61 \\
    LEMON-Mapping & 0.119 & 0.908 & \secondc{65.16} \\
    Ours & \firstc{0.080} & \firstc{0.945} & --- \\
    \bottomrule
  \end{tabular*}
  \begin{tablenotes}[flushleft]
    \footnotesize
    \item ---: Not applicable.
  \end{tablenotes}
  \end{threeparttable}
\end{table}

Table~\ref{table:map_compare_no_gt} shows that on \textit{Dormitory}, our method achieves the highest overlap coverage ($70.66\%$) while ranking second only to DCL-SLAM in thickness and planarity, whereas DCL-SLAM covers just $6.47\%$ of the overlapping area. On the self-collected sequences, our method matches Voxel-SLAM in thickness and closely matches it in planarity on \textit{Campus-East} and achieves the best thickness and planarity on \textit{Crescent-Bldg}. Qualitative views on \textit{Campus-East} (Fig.~\ref{fig:map_details}) confirm that our method aligns building facades and structural edges crisply across sessions, eliminating the double walls and ghosting artifacts present in the baseline maps.

\subsection{Ablation Study}

We conduct two ablation studies on \textit{TUHH}, \textit{Christ Church}, \textit{Library}, and \textit{Town} to isolate the contributions of spatial BA with information-guided splitting and Divergence PGO. Both studies report translational ATE RMSE and mean map entropy (MME), where MME is evaluated over each full reconstructed map using MapEval~\cite{mapeval} with a $0.05\,\mathrm{m}$ voxel size and a $0.1\,\mathrm{m}$ neighborhood radius.

\subsubsection{\textbf{Spatial BA Ablation}}

We compare five configurations: preprocessing only (\emph{Preproc.}), information-guided splitting without BA (\emph{$w/o$ BA}), spatial BA without splitting (\emph{$w/o$ split}), spatial BA with fixed-size splitting (\emph{Fixed split}), and our complete pipeline (\emph{Full}, Section~\ref{subsection:spatial_ba}). All configurations except \emph{Preproc.} then apply the final Divergence PGO. In \emph{$w/o$ BA}, the pairwise registration transforms $\mathbf{T}_{ij}^{\mathrm{reg}}$ within the split regions are passed directly to Divergence PGO without local BA. In \emph{Fixed split}, each verified overlap region is partitioned sequentially into blocks of $n_{\max}^{\mathrm{BA}}=120$ keyframes, discarding any remainder with fewer than $n_{\min}^{\mathrm{BA}}$ keyframes. Table~\ref{table:ba_ablation} also lists the median and maximum keyframe counts of the retained BA subproblems; this entry is omitted (``---'') for \emph{Preproc.}, which extracts no regions, and for \emph{$w/o$ BA}, which shares the exact same split regions as \emph{Full} but performs no local BA.

\begin{table}[t]
  \centering
  \caption{Spatial BA ablation.}
  \label{table:ba_ablation}
  \begin{threeparttable}
  \footnotesize
  \renewcommand{\arraystretch}{0.92}
  \renewcommand{\resultboxwidth}{4.3em}
  \setlength{\tabcolsep}{2pt}
  \begin{tabular*}{\columnwidth}{@{\extracolsep{\fill}}llccc@{}}
    \toprule
    Sequence & Variant & \makecell{ATE RMSE(m) $\downarrow$} & MME $\downarrow$ & \makecell{Region size\\(median/max)} \\
    \midrule
    \multirow{5}{*}{TUHH} & Preproc. & 0.8238 & -8.239 & --- \\
     & $w/o$ BA & \secondc{0.8052} & -8.170 & --- \\
     & $w/o$ split & 0.9508 & -8.235 & 143/933 \\
     & Fixed split & 0.8118 & \secondc{-8.249} & 47/120 \\
     & Full & \firstc{0.7694} & \firstc{-8.264} & 77/121 \\
    \midrule
    \multirow{5}{*}{\makecell[l]{Christ\\Church}} & Preproc. & 0.1331 & -8.360 & --- \\
     & $w/o$ BA & 0.1330 & -8.282 & --- \\
     & $w/o$ split & 2.5542 & -8.259 & 34.5/425 \\
     & Fixed split & \secondc{0.0791} & \secondc{-8.388} & 62/120 \\
     & Full & \firstc{0.05163} & \firstc{-8.396} & 68/114 \\
    \midrule
    \multirow{5}{*}{Library} & Preproc. & 3.275 & \secondc{-8.324} & --- \\
     & $w/o$ BA & 2.593 & -8.219 & --- \\
     & $w/o$ split & 1.984 & -8.312 & 571/571 \\
     & Fixed split & \secondc{1.241} & -8.242 & 52/120 \\
     & Full & \firstc{0.9495} & \firstc{-8.341} & 90.5/199 \\
    \midrule
    \multirow{5}{*}{Town} & Preproc. & 1.531 & -8.257 & --- \\
     & $w/o$ BA & 1.603 & -8.252 & --- \\
     & $w/o$ split & \secondc{1.409} & \secondc{-8.319} & 130/151 \\
     & Fixed split & 3.252 & -8.310 & 75.5/120 \\
     & Full & \firstc{1.056} & \firstc{-8.326} & 60/96 \\
    \bottomrule
  \end{tabular*}
  \begin{tablenotes}[flushleft]
    \footnotesize
    \item ---: Not applicable.
  \end{tablenotes}
  \end{threeparttable}
\end{table}

As reported in Table~\ref{table:ba_ablation}, \emph{Full} achieves the lowest ATE RMSE and MME across all four sequences. Compared with \emph{$w/o$ BA}, adding local spatial BA consistently reduces both trajectory error and map entropy, confirming that local BA refinement provides higher-precision constraints than pairwise registration alone.

Omitting region splitting (\emph{$w/o$ split}) causes BA to diverge on \textit{Christ Church} and degrades accuracy on the other sequences---most notably on the 571-keyframe region of \textit{Library} ($1.984\,\mathrm{m}$ vs.\ $0.9495\,\mathrm{m}$ for \emph{Full})---reflecting the difficulty of optimizing large unsplit regions. Conversely, \emph{Fixed split} improves over \emph{$w/o$ split} on those three sequences, but degrades trajectory accuracy on \textit{Town} ($3.252\,\mathrm{m}$ vs.\ $1.056\,\mathrm{m}$ for \emph{Full}), indicating that sequential partitioning by keyframe count without regard to geometric coupling is unreliable. By placing cuts along weak information boundaries while permitting strongly coupled regions (such as the 199-keyframe component on \textit{Library}) to remain intact, \emph{Full} outperforms both splitting baselines across all four sequences.

\subsubsection{\textbf{Divergence PGO Ablation}}

We next compare four factor-weighting schemes in the final PGO: per-sequence optimal fixed covariances (\emph{Fixed}), isotropic adaptive information (\emph{Scalar}), directional information with fixed scale (\emph{Geom.}), and our full divergence-derived post-BA information (\emph{Full}, Section~\ref{subsection:divergence_pgo}). In the normalized coordinates of Eq.~\eqref{eq:information_scaling}, \emph{Scalar} replaces each post-BA information matrix with an isotropic matrix of identical trace, whereas \emph{Geom.} preserves the eigenvectors and relative eigenvalue spectrum of $\widetilde{\boldsymbol{\Omega}}_{ij}^{\mathrm{post}}$ but rescales its trace to match that of \emph{Fixed}. For \emph{Fixed}, we sweep 25 covariance pairs by choosing $c\mathbf{I}_6$ independently from $c\in\{10^{-4},10^{-5},10^{-6},10^{-7},10^{-8}\}$ for BA-region and odometry factors, and select the combination that minimizes ATE RMSE on each sequence: $(10^{-4},10^{-8})$ on \textit{Town} and \textit{TUHH}, and $(10^{-5},10^{-5})$ on \textit{Christ Church} and \textit{Library}.

\begin{table}[t]
  \centering
  \caption{Divergence PGO ablation.}
  \label{table:divergence_ablation}
  \begin{threeparttable}
  \footnotesize
  \renewcommand{\arraystretch}{0.92}
  \renewcommand{\resultboxwidth}{4.3em}
  \setlength{\tabcolsep}{2pt}
  \begin{tabular*}{\columnwidth}{@{\extracolsep{\fill}}llcc}
    \toprule
    Sequence & Variant & \makecell{ATE RMSE(m) $\downarrow$} & MME $\downarrow$ \\
    \midrule
    \multirow{4}{*}{TUHH} & Fixed & \secondc{0.7838} & -8.234 \\
     & Scalar & 0.7927 & -8.232 \\
     & Geom. & 0.7852 & \secondc{-8.245} \\
     & Full & \firstc{0.7694} & \firstc{-8.264} \\
    \midrule
    \multirow{4}{*}{\makecell[l]{Christ\\Church}} & Fixed & 0.05736 & \secondc{-8.393} \\
     & Scalar & \secondc{0.05364} & -8.392 \\
     & Geom. & 0.05537 & \secondc{-8.393} \\
     & Full & \firstc{0.05163} & \firstc{-8.396} \\
    \midrule
    \multirow{4}{*}{Library} & Fixed & 1.437 & -8.228 \\
     & Scalar & \secondc{0.9633} & \secondc{-8.339} \\
     & Geom. & 1.023 & -8.321 \\
     & Full & \firstc{0.9495} & \firstc{-8.341} \\
    \midrule
    \multirow{4}{*}{Town} & Fixed & \secondc{1.188} & -8.279 \\
     & Scalar & 10.91 & \secondc{-8.309} \\
     & Geom. & \secondc{1.188} & -8.272 \\
     & Full & \firstc{1.056} & \firstc{-8.326} \\
    \bottomrule
  \end{tabular*}
  \end{threeparttable}
\end{table}

Table~\ref{table:divergence_ablation} shows that \emph{Full} achieves the best ATE RMSE and MME on every sequence, surpassing even the sequence-tuned \emph{Fixed} oracle. Preserving directional structure in \emph{Geom.} improves trajectory accuracy over \emph{Fixed} on \textit{Christ Church} and \textit{Library} while remaining comparable on \textit{TUHH} and \textit{Town}, whereas discarding directional information in \emph{Scalar} leads to severe drift on \textit{Town} ($10.91\,\mathrm{m}$ ATE RMSE) despite improving over \emph{Fixed} on \textit{Christ Church} and \textit{Library}, indicating that scalar weighting alone is unstable across scenes. Combining directional observability with divergence-derived evidence strength in \emph{Full} yields further gains in both global trajectory accuracy and local map sharpness.


\subsection{Relocalization Study}

To assess the downstream utility of the reconstructed maps, we perform global LiDAR relocalization experiments on MCD and Oxford using three distinct place-recognition descriptors: BTC~\cite{btc}, BEVPlace++~\cite{bevplace++}, and RING++~\cite{ring++}.

Query submaps are sampled every $10\,\mathrm{m}$ along the trajectories by aggregating a center scan with its five preceding and five succeeding scans; all 11 constituent scans are excluded from the target map during evaluation. Each relocalizer retrieves a candidate pose that is subsequently refined by a common GICP~\cite{gicp} pipeline, and a query is considered successful if its refined translational error is within $1\,\mathrm{m}$.

Let $\mathcal{Q}^{\mathrm{succ}}_{m,r}$ denote the set of queries localized successfully by relocalizer $r$ on the map reconstructed by method $m\in\mathcal{M}$, pooled across all evaluated sequences in both datasets. To exclude queries in featureless locations where no map enables localization, we evaluate each relocalizer $r$ on its \emph{union query set} $\mathcal{Q}_{\cup,r}$, which contains all queries that succeed in at least one compared mapping method:
\begin{equation}
    \mathcal{Q}_{\cup,r} = \bigcup_{m\in\mathcal{M}} \mathcal{Q}^{\mathrm{succ}}_{m,r}.
\end{equation}
Alongside the success rate (SR), $\mathrm{SR}^{m,r} = |\mathcal{Q}^{\mathrm{succ}}_{m,r}| / |\mathcal{Q}_{\cup,r}|$, we compute the failure-penalized RMSE (FP-RMSE):
\begin{equation}
  \begin{aligned}
    \mathrm{FP\text{-}RMSE}^{m,r}(C)
    &= \Biggl[\frac{1}{|\mathcal{Q}_{\cup,r}|}
      \Biggl(
      \sum_{q\in\mathcal{Q}^{\mathrm{succ}}_{m,r}} e_{q,m,r}^{2} \\
    &\qquad
      + \bigl|\mathcal{Q}_{\cup,r}
      \setminus\mathcal{Q}^{\mathrm{succ}}_{m,r}\bigr|C^{2}
      \Biggr)\Biggr]^{1/2},
  \end{aligned}
\end{equation}
where $e_{q,m,r}$ is the refined translational error and failed queries incur the threshold penalty $C=1\,\mathrm{m}$ in our experiment.

\begin{figure}[!t]
  \centering
  \includegraphics[width=1.0\linewidth]{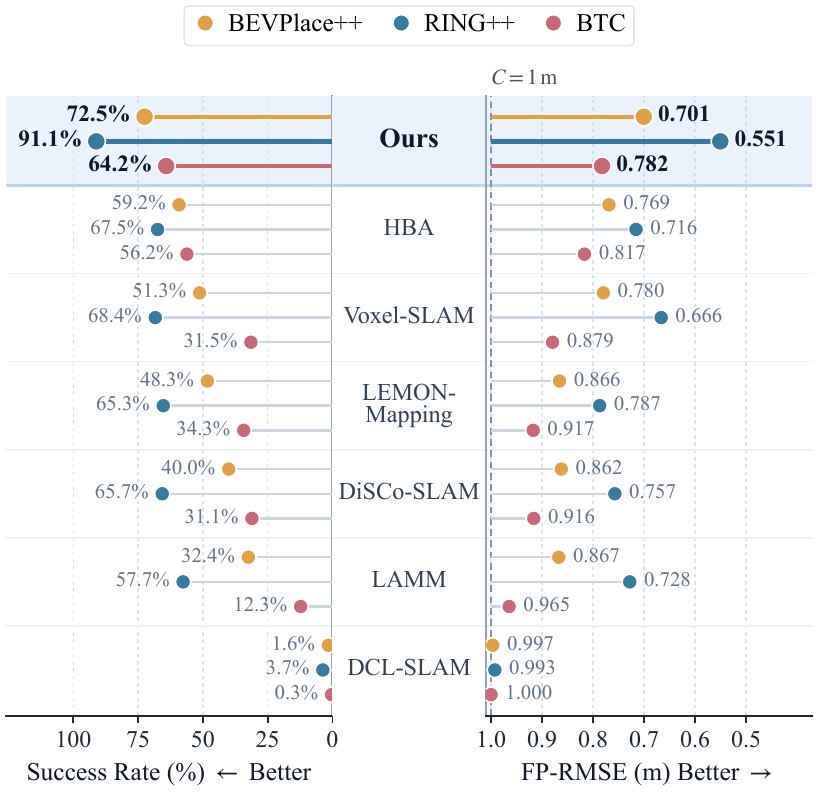}\\[2pt]
  {\footnotesize (a) Overall quantitative comparison across three descriptors}\\[6pt]
  \includegraphics[width=1.0\linewidth]{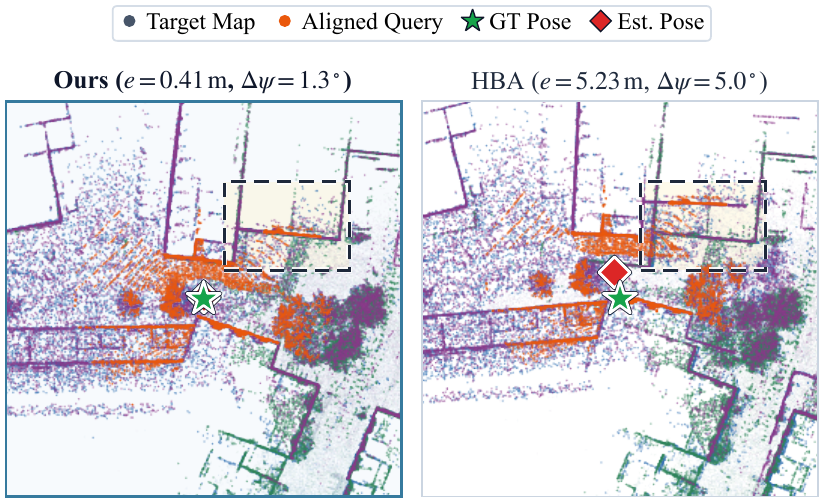}\\[2pt]
  {\footnotesize (b) Local relocalization example on \textit{KTH} (RING++)}
  \caption{Multi-session relocalization evaluation. \textbf{(a)}~Success rates (SR) on each relocalizer's union query set $\mathcal{Q}_{\cup,r}$ (left) and corresponding failure-penalized RMSE (FP-RMSE, $C=1\,\mathrm{m}$, right), ordered by average SR with both axes extending outward toward better performance. \textbf{(b)}~Representative local relocalization comparison on \textit{KTH} with RING++: our geometrically consistent map preserves a single sharp building facade and accurate alignment ($e=0.41\,\mathrm{m}$), whereas HBA exhibits cross-session double-wall ghosting (dashed box) that pulls the query scan onto the drifted wall ($e=5.23\,\mathrm{m}$).}
  \label{fig:relocation_compare}
\end{figure}

As shown in Fig.~\ref{fig:relocation_compare}(a), maps produced by DIVE-Mapping yield the highest relocalization success rate and lowest FP-RMSE across all three descriptors, demonstrating that improved cross-session geometric consistency directly benefits downstream global localization. Fig.~\ref{fig:relocation_compare}(b) shows a qualitative relocalization example on \textit{KTH}, where our map avoids multi-session wall ghosting and prevents the query scan from locking onto a drifted surface layer.

\subsection{Region Extraction Study}
\label{subsection:region_extraction_study}

We next compare loop-centered region extraction (\emph{Loop}), adapted from LEMON-Mapping~\cite{lemonmapping}, against our trajectory-based spatial search (\emph{Spatial}) on \textit{NTU}, \textit{Keble College}, and \textit{Dormitory}. Both variants take the same coarsely aligned trajectories and scans as input and share identical RAP--GICP validation, information-guided splitting, spatial BA, and Divergence PGO stages.

Given the input keyframe set $\mathcal{V}_{\mathrm{eval}}$, \emph{Loop} uses the ICP-verified BTC~\cite{btc} loop closures from the preprocessing stage; each loop closure $(i,j)$ defines a spherical window of radius $r_{\mathrm{loop}}=5\,\mathrm{m}$ around its midpoint:
\begin{equation}
    \begin{aligned}
    \mathbf{c}_{ij}&=\tfrac{1}{2}(\mathbf{x}_i+\mathbf{x}_j),\\
    \mathcal{W}_{ij}&=\{k\in\mathcal{V}_{\mathrm{eval}}:
    \|\mathbf{x}_k-\mathbf{c}_{ij}\|\leq r_{\mathrm{loop}}\},
    \end{aligned}
    \label{eq:loop_region_window}
\end{equation}
and overlapping windows (those sharing at least one keyframe) are merged transitively before registration validation. Let $\mathcal{R}_m$ denote the set of verified overlap regions extracted by method $m\in\{\mathrm{Loop},\mathrm{Spatial}\}$ prior to region splitting, and let $\mathcal{U}_m=\bigcup_{R\in\mathcal{R}_m}R$ denote the union of keyframes covered by those regions. We define the relative coverage (RC) as
\begin{equation}
    \mathrm{RC}_m=100\,
    \frac{|\mathcal{U}_m|}
    {|\mathcal{U}_{\mathrm{Loop}}\cup\mathcal{U}_{\mathrm{Spatial}}|}\,\%.
    \label{eq:region_relative_coverage}
\end{equation}

\begin{table}[t]
  \centering
  \caption{Region extraction comparison.}
  \label{table:region_extraction_study}
  \begin{threeparttable}
  \footnotesize
  \setlength{\tabcolsep}{2pt}
  \begin{tabular*}{\columnwidth}{@{\extracolsep{\fill}}llcccc@{}}
    \toprule
    Sequence & Method & \makecell{No. of\\regions} & \makecell{Region size\\(median/max)} & RC (\%) $\uparrow$ & \makecell{ATE RMSE(m) $\downarrow$} \\
    \midrule
    \multirow{2}{*}{NTU} & Loop & 16 & 7/40 & 16.12 & 1.815 \\
     & Spatial & 6 & 55/587 & \textbf{100.00} & \textbf{1.029} \\
    \midrule
    \multirow{2}{*}{\makecell[l]{Keble\\College}} & Loop & 3 & 68/1399 & 98.76 & 0.1772 \\
     & Spatial & 3 & 68/1431 & \textbf{99.67} & \textbf{0.1048} \\
    \midrule
    \multirow{2}{*}{Dormitory} & Loop & 6 & 18/27 & 42.80 & 1.951 \\
     & Spatial & 5 & 48/120 & \textbf{91.36} & \textbf{1.084} \\
    \bottomrule
  \end{tabular*}
  \end{threeparttable}
\end{table}

\begin{figure}[t]
  \centering
  \includegraphics[width=\linewidth]{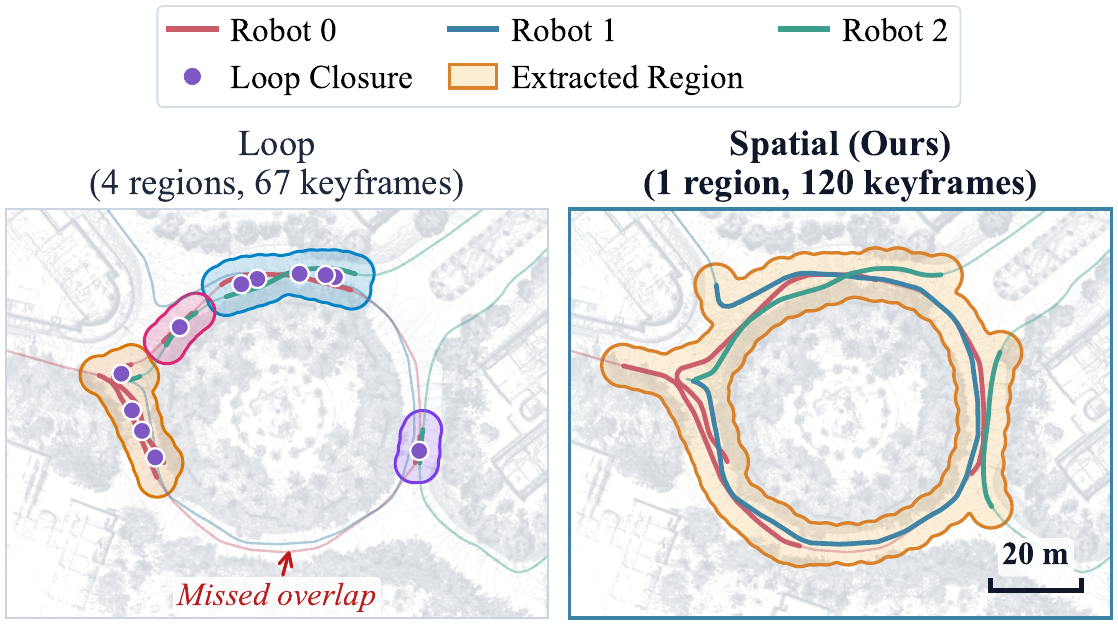}
  \caption{Qualitative comparison of region extraction on the roundabout overlap of \textit{Dormitory}. \textbf{Left}: \emph{Loop} extracts four fragmented regions (67 keyframes) centered around verified BTC loop closures, leaving the southern overlap arc uncovered where no loop closures are detected. \textbf{Right}: \emph{Spatial} (ours) connects all spatially proximate keyframes into a single continuous region covering the full roundabout overlap (120 keyframes).}
  \label{fig:region_extraction_compare}
\end{figure}

Table~\ref{table:region_extraction_study} shows that \emph{Spatial} achieves higher RC and lower final ATE RMSE on all three sequences. On \textit{NTU} and \textit{Dormitory}, where loop detections are sparse, \emph{Loop} captures only $16.12\%$ and $42.80\%$ of the overlapping keyframes in small, fragmented windows, whereas \emph{Spatial} reaches $100.00\%$ and $91.36\%$ RC with larger continuous overlap regions and reduces ATE RMSE by $43.3\%$ and $44.4\%$, respectively. Fig.~\ref{fig:region_extraction_compare} illustrates this contrast on the roundabout area of \textit{Dormitory}: \emph{Loop} fragments the overlap into four isolated windows around detected loop closures and misses the southern arc entirely, whereas \emph{Spatial} merges the entire roundabout overlap into one continuous region. Even on \textit{Keble College}, where dense loop closures already allow \emph{Loop} to reach $98.76\%$ RC, \emph{Spatial} attains $99.67\%$ RC and further lowers the ATE RMSE from $0.1772\,\mathrm{m}$ to $0.1048\,\mathrm{m}$.

\subsection{Metric Divergence Study}
\label{subsection:metric_study}

In this section, we examine the statistical distribution of metric divergence across the real-world datasets and characterize its sensitivity to controlled pose, overlap, and noise perturbations on synthetic point clouds.

\subsubsection{\textbf{Cross-Dataset Divergence Distributions}}

Table~\ref{table:metric_distributions} summarizes the post-BA metric divergence $D_{ij}$ over all accepted BA-region pairs $(i,j)\in\mathcal{E}^{\mathrm{BA}}$ satisfying $D_{ij}\leq\tau_D$ and $N_{ij}^{\mathrm{eff}}\geq N_{\min}^{\mathrm{eff}}$. Across five datasets acquired with distinct LiDAR types and spanning diverse indoor and outdoor environments, the median post-BA divergence remains within $0.12$--$0.28\,\mathrm{m}$ with tight interquartile ranges ($Q_1$--$Q_3$). This consistent range indicates that metric divergence preserves a comparable physical scale across different LiDAR sensors, supporting the use of a shared acceptance threshold $\tau_D$ without dataset-specific retuning.

\begin{table}[t]
  \centering
  \caption{Cross-dataset divergence distributions.}
  \label{table:metric_distributions}
  \footnotesize
  \setlength{\tabcolsep}{3pt}
  \begin{tabular*}{\columnwidth}{@{\extracolsep{\fill}}lccc@{}}
    \toprule
    Dataset & $n_{\mathrm{eval}}$ & \makecell{Median $D$ (m)} & \makecell{$Q_1$--$Q_3$ (m)} \\
    \midrule
    MCD & 6079 & 0.1616 & 0.1472--0.1783 \\
    Oxford & 12553 & 0.1192 & 0.1097--0.1311 \\
    S3E & 3187 & 0.2831 & 0.2257--0.3588 \\
    LVIG & 2225 & 0.1896 & 0.1804--0.2065 \\
    Self & 7191 & 0.2597 & 0.2033--0.3507 \\
    \bottomrule
  \end{tabular*}
\end{table}

\subsubsection{\textbf{Response to Controlled Pose, Overlap, and Noise Changes}}

\begin{figure}[t]
  \centering
  \includegraphics[width=\linewidth]{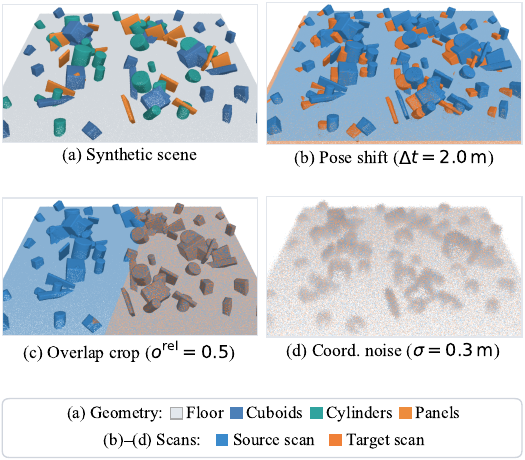}
  \caption{Representative synthetic scene and controlled perturbation examples used in the metric-divergence study, displayed in the canonical scene frame. \textbf{(a)}~Geometric primitives comprising the ground plane, cuboids, cylinders, and tilted panels. \textbf{(b)}~Translational pose perturbation ($\Delta t = 2.0\,\mathrm{m}$) applied along the source-frame $x$-axis under global scene rotation. \textbf{(c)}~Overlap reduction ($o^{\mathrm{rel}} = 0.5$) obtained by cropping the target scan with a plane orthogonal to the target-frame $x$-axis at $\mathbf{T}_{ij}^{\star}$. \textbf{(d)}~Independent per-axis Gaussian coordinate noise ($\sigma_{\mathrm{noise}} = 0.3\,\mathrm{m}$) added to both source and target scans at $\mathbf{T}_{ij}^{\star}$.}
  \label{fig:synthetic_scenes}
\end{figure}

\begin{figure*}[t]
  \centering
  \includegraphics[width=\textwidth]{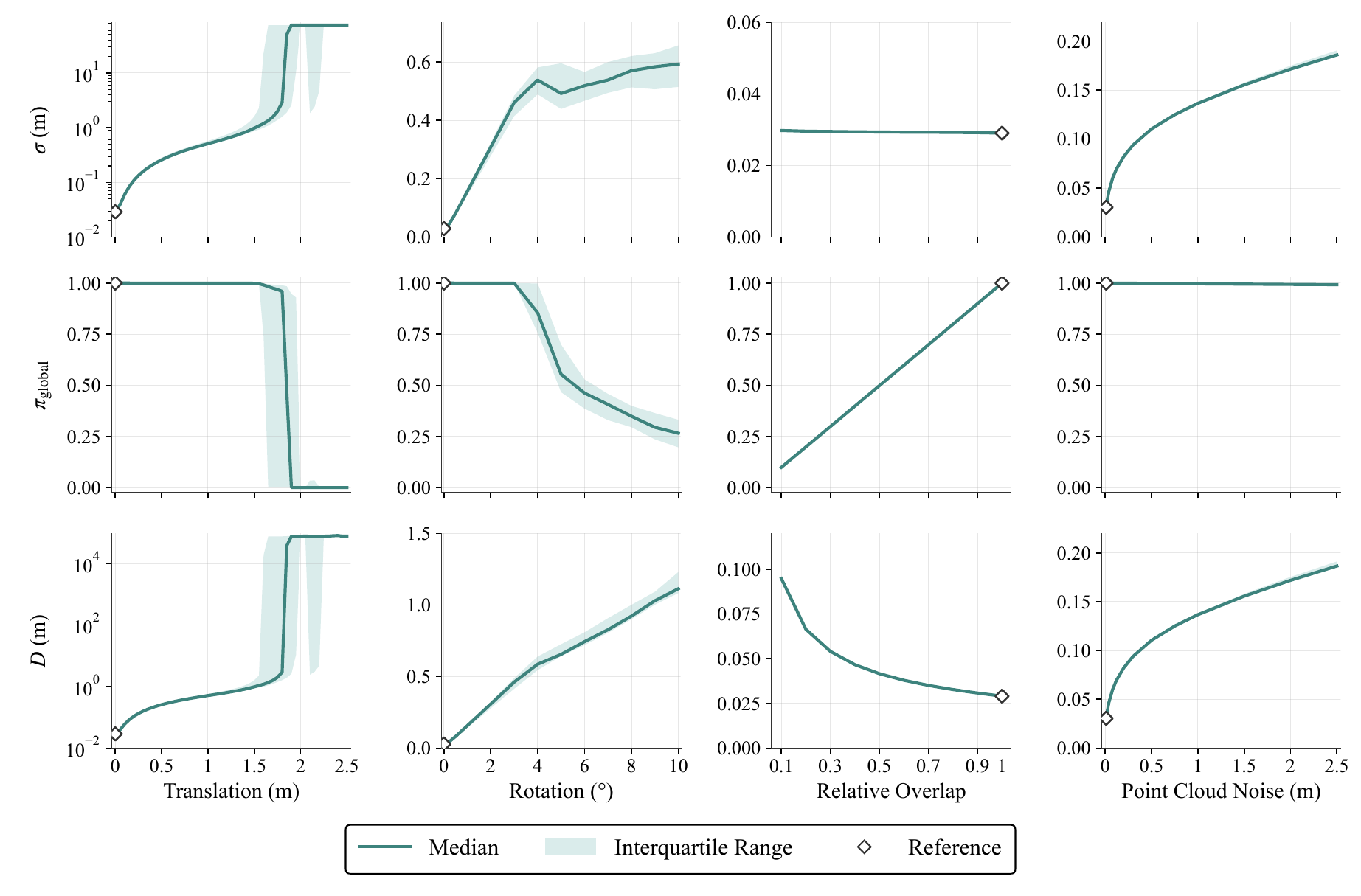}
  \caption{Metric response to controlled perturbations in synthetic scenes. Columns correspond to translation, rotation, relative overlap, and point-cloud noise; rows show $\sigma$, $\pi^{\mathrm{global}}$, and $D$. Lines and shaded bands show medians and interquartile ranges. Diamonds mark the corresponding reference medians.}
  \label{fig:metric_controlled}
\end{figure*}

We construct three synthetic $50\,\mathrm{m}\times40\,\mathrm{m}$ scenes containing ground planes, tilted panels, cuboids, and cylinders in two global orientations, yielding six reference source--target scan pairs (Fig.~\ref{fig:synthetic_scenes}(a)). Each scan is sampled independently from visible surfaces at $600\,\text{points}/\mathrm{m}^2$ and voxel-downsampled at $v_{\mathrm{div}}=0.05\,\mathrm{m}$. For the pose and overlap tests, independent zero-mean Gaussian noise with standard deviation $0.01\,\mathrm{m}$ per axis is added; for the noise test, the per-axis standard deviation is varied over 13 levels from the $0.01\,\mathrm{m}$ reference level to $2.50\,\mathrm{m}$, with denser sampling at small noise scales and $0.50\,\mathrm{m}$ steps above $1.00\,\mathrm{m}$.

Starting from the ground-truth transformation $\mathbf{T}_{ij}^{\star}$, we perturb translation ($0.05$ to $2.50\,\mathrm{m}$ in $0.05\,\mathrm{m}$ steps) and rotation ($0.1^\circ, 0.25^\circ, 0.5^\circ, 1^\circ$, and $2^\circ$--$10^\circ$ in $1^\circ$ steps) along the six signed coordinate axes of the source frame. To vary overlap at fixed $\mathbf{T}_{ij}^{\star}$, we crop the target cloud $P_j$ with planes along the six signed target axes. Letting $c_{ij}(Q)$ denote the fraction of source points with a nearest neighbor in target cloud $Q$ at $\mathbf{T}_{ij}^{\star}$, the relative overlap of a cropped cloud $P'_j$ is
\begin{equation}
    o_{ij}^{\mathrm{rel}}=
    \frac{c_{ij}(P'_j)}{c_{ij}(P_j)},
    \qquad c_{ij}(P_j)>0,
    \label{eq:metric_relative_overlap}
\end{equation}
evaluated at nominal levels from $0.9$ down to $0.1$. Each perturbation or noise level is evaluated across all six pairs and six directions (or six random seeds for noise), giving 36 trials per level; representative perturbations are illustrated in Fig.~\ref{fig:synthetic_scenes}(b)--(d). To evaluate the full metric response across extreme perturbations and low-overlap levels, we increase the maximum number of EM iterations from 50 to 200 and disable the minimum-support gate $N_{\min}^{\mathrm{eff}}$ in this controlled study, requiring only at least 6 gated correspondences ($N_{ij}^{\mathrm{gate}}\geq 6$) to perform the EM update, while keeping all other metric-divergence parameters identical to Table~\ref{table:parameters}.

Fig.~\ref{fig:metric_controlled} plots the median and interquartile range of $\sigma$, $\pi^{\mathrm{global}}$, and $D$. Under small translational and rotational perturbations, $\sigma$ increases while $\pi^{\mathrm{global}}$ remains near one; as the perturbation grows, $\pi^{\mathrm{global}}$ decreases and $D$ exhibits an overall rise. In the overlap test at $\mathbf{T}_{ij}^{\star}$, $\sigma$ stays nearly constant because the remaining overlapping surfaces preserve their local geometric consistency, whereas $\pi^{\mathrm{global}}$ decreases with relative overlap, causing $D$ to increase even when the inlier residual scale is small. Conversely, under increasing point-cloud noise at $\mathbf{T}_{ij}^{\star}$, $\pi^{\mathrm{global}}$ remains near one while $\sigma$ and $D$ grow with the noise level, showing that $D$ jointly reflects inlier residual scale and overlap support.

The behavior under large translational perturbations follows from the mixture model's assumptions: the truncated half-normal component models compact, noise-dominated inlier residuals of registered surfaces, while the uniform component models dispersed outliers. Large rigid translations shift surfaces far enough to violate this inlier regime, causing an abrupt transition in both $\sigma$ and $\pi^{\mathrm{global}}$ and a corresponding rise in $D$ that reflects severe misalignment. In practice, however, only pairs that pass the divergence and minimum-support gates ($D_{ij}\leq\tau_D$ and $N_{ij}^{\mathrm{eff}}\geq N_{\min}^{\mathrm{eff}}$) are retained; severely misaligned pairs with large $D$ fail the gate and are never used, so the retained divergence values only describe well-registered scan pairs with sufficient shared geometry, within which $\pi^{\mathrm{global}}$, $\sigma$, and $D$ change more gradually, as shown in Table~\ref{table:metric_distributions}.

\subsection{Runtime Report}
\label{subsection:runtime_report}

Finally, we compare the runtime and peak memory consumption of DIVE-Mapping and HBA~\cite{hba} across five representative sequences spanning MCD, Oxford, S3E, LVIG, and the self-collected dataset. Both methods directly load the precomputed coarse preprocessing outputs and are timed from input loading through the completion of their respective pipelines using 16 CPU threads over 10 independent runs per sequence. Peak memory is measured by sampling the aggregate resident set size (RSS) of the main process and all worker processes every $100\,\mathrm{ms}$.

\begin{figure}[!t]
  \centering
  \includegraphics[width=1.0\linewidth]{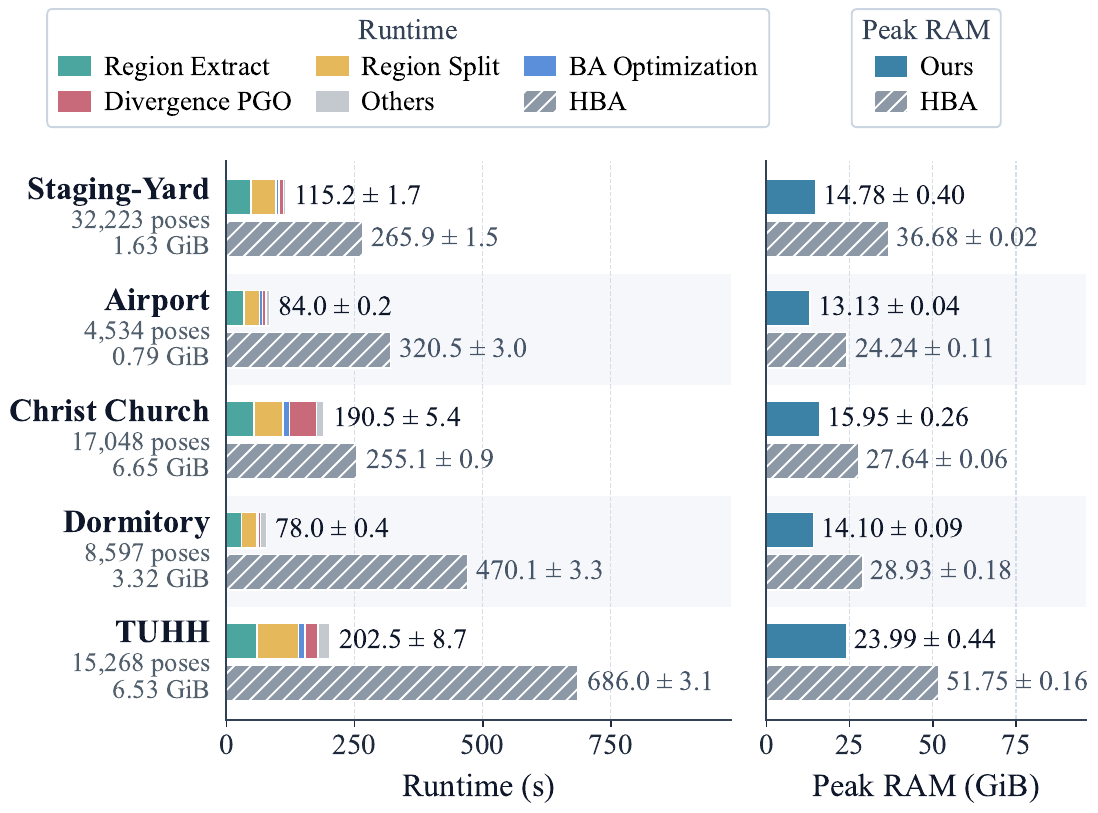}
  \vspace{-1.5em}
  \caption{Runtime and peak RAM comparison. Bars show mean runtime (left, with our method decomposed into mean component runtimes) and mean peak RAM (right); ``Others'' includes I/O and data preparation. Annotations report mean $\pm$ sample standard deviation over 10 runs. Sequence labels give input pose counts and point-cloud file sizes. Preprocessing is excluded.}
  \label{fig:runtime}
\end{figure}

As shown in Fig.~\ref{fig:runtime}, DIVE-Mapping runs $1.3\times$--$6.0\times$ faster and uses $42.3\%$--$59.7\%$ less peak RAM than HBA across all five sequences. Within our pipeline, pairwise registration and divergence evaluation during region extraction and splitting account for the majority of the runtime, whereas restricting BA to verified, size-controlled overlap subregions keeps spatial BA lightweight across all sequences and keeps Divergence PGO modest even on densely overlapping graphs such as \textit{Christ Church}.

\section{Conclusion}
This paper presented DIVE-Mapping, a metric-divergence-guided framework that refines coarsely aligned multi-session LiDAR trajectories into globally consistent large-scale 3D maps. By evaluating alignment quality and directional observability directly on registered point clouds, the framework establishes a single physically interpretable geometric criterion that governs both pre-BA subproblem decomposition and post-BA global pose-graph fusion without stage-specific heuristics or per-dataset weight tuning. Extensive evaluations across six public and self-collected datasets spanning five LiDAR sensor types---including heterogeneous multi-LiDAR sequences and multi-flight UAV acquisitions---confirmed that this unified design consistently improves trajectory accuracy, map geometry, and downstream global relocalization using a single parameter set, while substantially reducing runtime and peak memory compared with HBA~\cite{hba}.

Two main avenues remain for future work. First, because candidate associations are extracted from coarsely aligned trajectories and validated pairwise, dense overlap regions incur quadratic registration and divergence-evaluation costs. We plan to introduce spectral and information-theoretic graph sparsification prior to registration so that only a connectivity-preserving subset of candidate edges is evaluated. Second, we aim to relax the reliance on initial trajectory alignment under severe drift and extend the metric-divergence formulation to long-term map maintenance in environments undergoing structural change.



\bibliographystyle{IEEEtran}
\bibliography{reference}
\vfill

\end{document}